\pdfoutput=1
\documentclass[pdflatex,sn-mathphys-num]{sn-jnl}

\usepackage{graphicx}%
\graphicspath{{./}}
\usepackage{multirow}%
\usepackage{amsmath,amssymb,amsfonts}%
\usepackage{booktabs}%
\usepackage{xcolor}%
\usepackage{tikz}%
\usetikzlibrary{positioning, fit, backgrounds, arrows.meta, calc}
\usepackage{etoolbox}%
\usepackage{orcidlink}%
\makeatletter
\patchcmd{\@maketitle}{\vskip21pt}{\vskip0pt}{}{}
\patchcmd{\@maketitle}{\vskip20pt}{\vskip8pt}{}{}
\patchcmd{\@maketitle}{\vskip20pt}{\vskip8pt}{}{}
\patchcmd{\@maketitle}{\vskip24pt}{\vskip8pt}{}{}
\patchcmd{\@maketitle}{\vskip24pt}{\vskip8pt}{}{}
\patchcmd{\keywordhead}{\addvspace{10pt}}{\addvspace{4pt}}{}{}
\patchcmd{\@maketitle}{\newpage\null}{\newpage\null\enlargethispage{\baselineskip}}{}{}
\def\addressfont{\reset@font\fontsize{9bp}{11bp}\selectfont\titraggedcenter}
\renewcommand\abstracthead{\@startsection{section}{1}{\z@}{-8pt \@plus0ex \@minus0ex}{3pt}{\abstractheadfont}}
\makeatother

\begin{document}

\title[Monocular-Inertial Multi-Gate State Estimation for Drone Racing]{Monocular-Inertial Multi-Gate State Estimation for Real-Time Autonomous Drone Racing}

\author*[1,2]{\fnm{Rodrigo} \sur{Da-Silva-Gomez}\,\orcidlink{0009-0002-7990-1815}}\email{r.dasilva@upm.es}

\author[1,2]{\fnm{Javier} \sur{Melero-Deza}\,\orcidlink{0000-0002-1420-2960}}

\author[1,2]{\fnm{Rafael} \sur{Perez-Segui}\,\orcidlink{0000-0002-9508-1055}}

\author[1,4]{\fnm{Miguel} \sur{Fernandez-Cortizas}\,\orcidlink{0000-0002-3822-075X}}

\author[1,3]{\fnm{Martín} \sur{Molina}\,\orcidlink{0000-0001-7145-1974}}

\author[1,2]{\fnm{Pascual} \sur{Campoy}\,\orcidlink{0000-0002-9894-2009}}

\affil[1]{\orgdiv{Computer Vision and Aerial Robotics Group (CVAR)}, \orgname{Universidad Politécnica de Madrid}, \orgaddress{\city{Madrid}, \country{Spain}}}

\affil[2]{\orgdiv{Centre for Automation and Robotics (C.A.R.)}, \orgname{Universidad Politécnica de Madrid (UPM-CSIC)}, \orgaddress{\city{Madrid}, \country{Spain}}}

\affil[3]{\orgdiv{Department of Artificial Intelligence}, \orgname{Universidad Politécnica de Madrid}, \orgaddress{\city{Madrid}, \country{Spain}}}

\affil[4]{\orgdiv{Automation and Robotics Research Group (ARG), Interdisciplinary Centre for Security, Reliability and Trust (SnT)}, \orgname{University of Luxembourg}, \orgaddress{\city{Luxembourg}, \country{Luxembourg}}}

\abstract{Autonomous drone racing requires traversing a known sequence of gates at high speed while localizing onboard without GPS, where small errors rapidly lead to failure. Visual-inertial odometry (VIO), the standard solution, accumulates drift and degrades under motion blur in aggressive flight. Gates at known positions can remove this drift, as each detection provides an absolute, drift-free geometric constraint. Several recent systems still keep VIO alongside the gates, with its cost and blur sensitivity, while gate-only pipelines are limited by how precisely gates are detected and how fully their geometry is used. We present a gate-only real-time system using just a monocular rolling-shutter camera and an inertial measurement unit, with three contributions. First, we introduce a gate-corner detector trained predominantly on synthetic imagery, with domain adaptation to bridge the sim-to-real gap and a keypoint loss for geometric precision. Second, we propose a multi-gate global Perspective-n-Point formulation that fuses the corners of all visible gates into a single, well-conditioned pose. Third, we develop a dual-state Kalman filter that compensates for perception latency and shields the flight controller from the abrupt corrections of sparse updates. On a public high-speed racing dataset, the system achieves decimetre-level accuracy, comparable to the strongest prior monocular approach but without a VIO front-end, whereas inertial and visual-inertial baselines drift by metres. A robustness study shows graceful degradation as detections worsen. Deployed onboard at the Abu Dhabi Autonomous Racing League (A2RL), the system ran in real time and completed full multi-lap races from qualifying to the finals.}



\maketitle

\section{Introduction}

Autonomous drone racing pushes onboard perception and control to their limits, requiring agile flight through a sequence of gates at speeds where small estimation errors translate into missed gates or crashes \cite{Survey-Scaramuzza}. In competitions such as AlphaPilot \cite{AIRR-AlphaPilot-Scaramuzza, AIRR-Mavlab} and the Abu Dhabi Autonomous Racing League (A2RL), the track layout is known in advance but the drone still flies in a Global Positioning System (GPS)-denied environment, so the position it commands must come entirely from onboard sensing.
The central problem addressed in this work is real-time, drift-free, global localization of a racing drone against a known gate map, at high speed, using only onboard visual and inertial sensing.

General-purpose GPS-denied state estimation recovers ego-motion by fusing camera and inertial data: visual-inertial odometry \cite{VINS-Mono-Qin, OpenVINS-Geneva}, filter-based estimators such as MSCKF \cite{MSCKF-Mourikis}, and full simultaneous localization and mapping (SLAM) \cite{ORB-SLAM-3-Campos} track features to recover incremental motion. Such estimators do not fit racing well: they drift without global corrections and lose features under high-speed motion blur \cite{Imu-Cam-Giuseppe}, and feature tracking competes for compute with the high-rate estimation the controller needs. An absolute reference removes this drift, but instrumenting a course with fiducial markers \cite{AprilTag2-Wang} is impractical in competition. The gates themselves, however, are natural landmarks whose 3D positions are already in the circuit map, an ideal reference for absolute, drift-free localization through Perspective-n-Point (PnP) estimation.

Exploiting gates as landmarks hinges on localizing their corners accurately and unambiguously: at racing standoff distances, a small keypoint error becomes a large pose error after PnP. Gate perception methods differ in what they regress, and each falls short of the precise, unambiguous corners a geometric solver needs. PencilNet \cite{PencilNet-Pham} predicts a compact per-gate pose tuple of centre, distance, and orientation, which suits reactive navigation but provides no corner correspondences for a geometric solver and is too coarse for a precise map-frame pose. AlphaPilot \cite{AIRR-AlphaPilot-Scaramuzza} instead detects corners as heatmaps and then recovers which corner belongs to which gate through a separate part-affinity-field association stage, an added post-processing step that can bind corners to the wrong gate when gates overlap in the image. Direct corner keypoint regressors such as YOLO-Pose \cite{YOLO-Pose-Maji} and the YOLO11 family \cite{YOLO11-Jocher} avoid this association step but are trained to maximize detection overlap rather than coordinate accuracy, so they tolerate exactly the small residuals that dominate PnP error. Specializing any of these for racing is further limited by the scarcity of labelled real imagery.

Precise corners help only if the pose solve exploits them fully. A single gate is a near-planar target whose corners constrain depth weakly, so the resulting pose is poorly conditioned. Fusing corners from several gates at different depths removes this degeneracy, but requires first matching each detection to the correct gate in the map; the closest prior multi-gate work \cite{MonoRace-Mavlab} limits this to the two nearest gates, leaving most of the visible geometry unused.

Finally, feeding sparse gate updates to a high-rate filter on a racing drone raises two problems that prior racing work leaves largely implicit. Each correction is stale by the tens of milliseconds between image capture and pose availability; and because gates are only intermittently visible, a correction after a long gap is large and, published as-is, reaches the controller as an abrupt setpoint jump.

In this work we present a complete onboard localization system that closes these gaps. Its main contributions are:
\begin{itemize}
    \item A gate-corner keypoint detector that needs labelled real imagery only for validation: it is trained on synthetic renders of the known circuit, closed to the real domain by unpaired image-to-image adaptation, with a Euclidean-distance keypoint loss replacing the default overlap-based Object Keypoint Similarity (OKS) objective for the geometric corner precision PnP requires.
    \item A multi-gate global PnP formulation that assigns every detection to the map and fuses the 2D--3D correspondences from all visible gates into a single non-planar pose solve, improving accuracy over per-gate PnP and generalizing beyond the two-gate case of prior work.
    \item A dual-state extended Kalman filter (EKF) estimator that decouples the internal filter state from the controller-facing output through exponential (alpha) smoothing of the global map-frame correction, so the large pose corrections from sparse updates are not passed to the controller as abrupt jumps.
\end{itemize}
We validate the complete system through onboard, real-time deployment in the A2RL competition, where it completed multiple full circuits at competitive lap times, and through a systematic degradation study on the Technology Innovation Institute (TII) racing dataset that characterizes how detection noise, update rate, and latency affect fusion accuracy, a robustness characterization not previously reported for gate-based racing localization.
 \section{Related Work}
\label{sec:related}

\subsection{Localization Methods in Drone Racing}

Visual-inertial odometry (VIO) and SLAM are the dominant paradigm for GPS-denied localization \cite{Towards-Robust-Perception-Scaramuzza}. Filter-based estimators such as MSCKF \cite{MSCKF-Mourikis} and OpenVINS \cite{OpenVINS-Geneva} propagate uncertainty through predict-update cycles at control-compatible rates, while optimization-based systems such as VINS-Mono \cite{VINS-Mono-Qin}, ORB-SLAM3 \cite{ORB-SLAM-3-Campos}, and ICE-BA \cite{VI-SLAM-Bundle-Liu} solve nonlinear least-squares over temporal windows, trading computation for accuracy; learned inertial odometry \cite{TLIO-Liu, AirIO-Qiu} reduces reliance on visual features but remains an odometry formulation. All estimate motion incrementally and so accumulate drift without an external reference. Racing aggravates this: motion blur and high angular rates degrade feature tracking \cite{Imu-Cam-Giuseppe}, and the same effects make loop closure unreliable, since the incidental features it relies on are seldom redetected consistently from lap to lap, unlike the pre-mapped gates a known-map method can anchor to; feature extraction also competes for compute with the high-rate estimation the controller requires, and on embedded flight computers of the class used here monocular VIO front-ends are CPU-bound, occupying one to several full cores for continuous feature tracking and windowed optimization \cite{VIO-Jetson-Benchmark-Jeon}.

Absolute references remove drift, but instrumenting a course with fiducial markers \cite{AprilTag2-Wang, Aruco-GarridoJurado}, centimetre-accurate in controlled settings \cite{Markers-Localization-Pascual}, is impractical in competition and unreliable under racing-speed blur. Race gates avoid this trade-off: they are already part of the track, their 3D positions are given by the circuit map, and their scale keeps them detectable under difficult imaging conditions.

Racing systems span modular pipelines to end-to-end policies \cite{Survey-Scaramuzza}. AlphaPilot \cite{AIRR-AlphaPilot-Scaramuzza} and the 2019 AIRR winner \cite{AIRR-Mavlab} established gate detections fused with inertial sensing as the primary localization reference, MonoRace \cite{MonoRace-Mavlab, ADR-VINS-Azhari} carried the modular approach to champion-level performance from a monocular rolling-shutter camera, OYO-TII \cite{OYO-TII-Bosello} demonstrated pro-level racing in uninstrumented arenas, and SkyDreamer \cite{SkyDreamer-Mavlab} pursues interpretable end-to-end control. A recurring recent pattern retains VIO and uses gates to correct its drift: Nov\'ak et al. \cite{A2RL-Finalist-Novak} fuse VIO, inertial measurement unit (IMU) data, and landmarks through an explicit drift-compensation model, Azhari et al. \cite{DriftCorrected-VIO-Azhari} correct monocular VIO with perception-aware planning, and
Perez-Saura et al. \cite{PoseGraph-PerezSaura} fuse VIO with semantic gate detections in a dual pose-graph. This recent trend reintroduces a VIO front-end, and with it the cost and blur sensitivity a known map should let a racing system shed. The gate-first pipelines that forgo VIO show this is avoidable, but the value they extract from the map is still bounded by how precisely gates are detected and how fully their geometry is fused, which existing systems address only in part.

\subsection{Gate Localization and Keypoint Detection}

Gate perception systems differ in what they regress. GateNet \cite{GateNet-Pham} and PencilNet \cite{PencilNet-Pham} predict a compact pose tuple of gate centre, distance, and orientation, which suits reactive navigation but discards the correspondences a geometric solver needs. Recovering explicit corners instead raises the question of which corner belongs to which gate. MonoRace \cite{MonoRace-Mavlab} detects gate edges in a segmentation mask, intersects them to localize the inner and outer corners, and assigns each corner to its gate against corner priors reprojected from the current state estimate; when several gates overlap, however, their masks merge into a single region and this per-gate separation breaks down. AlphaPilot \cite{AIRR-AlphaPilot-Scaramuzza} detects the corners as heatmaps and associates them to gates with part-affinity fields, a learned bipartite matching along the gate edges; because the affinity evidence is averaged where the edges of different gates coincide, the matching can still bind corners to the wrong gate under strong overlap. The two pipelines are very different, yet both rely on a separate corner-to-gate association stage that overlap degrades. Direct corner keypoint regression removes that stage: it detects each gate as an instance and regresses its corners jointly, so which corner belongs to which gate is decided by the detection itself, solved by design rather than by a separate association step. This is the representation of one-stage keypoint detectors such as the YOLO-Pose family \cite{YOLO-Pose-Maji, YOLO11-Jocher}, adopted in racing by the TII Racing stack \cite{OYO-TII-Bosello} and by ADR-VINS \cite{ADR-VINS-Azhari}, whose one-stage detector outputs the four corners per gate.

Regardless of representation, the detector must still be trained, and labelled real racing imagery at the precision a geometric solver demands is the practical bottleneck. Early systems annotated real data by hand \cite{AIRR-AlphaPilot-Scaramuzza, OYO-TII-Bosello}, which scales poorly across tracks, gate designs, and lighting. Semi-synthetic compositing of randomized gate renders onto real backgrounds, pioneered by Jung et al. \cite{Perception-Guidance-Jung} and adopted by MonoRace \cite{MonoRace-Mavlab} with geometric and photometric augmentation over a small labelled set, reduces this cost, and Loquercio et al. \cite{DDR-Scaramuzza} trained entirely in simulation with domain randomization \cite{Synthetic-Data-Tremblay} and transferred zero-shot, as does PencilNet \cite{PencilNet-Pham} via a pencil filter that suppresses appearance.

These succeed because their downstream task is coarse: waypoint regression and reactive flight tolerate errors a PnP solve does not, and when the objective is an accurate map-frame pose the residual gap left by randomization alone limits geometric accuracy. Unpaired image-to-image translation, introduced by CycleGAN \cite{CycleGAN-Zhu} and reformulated contrastively in Contrastive Unpaired Translation (CUT) \cite{CUT-Park}, closes this gap without paired supervision, and Carlotti et al. \cite{GeomConsistency-Carlotti} show geometric consistency can supply the adaptation signal for racing gates without manual labels.

Whatever the data strategy, general-purpose keypoint detectors are trained for a different objective than geometric estimation. YOLO-Pose \cite{YOLO-Pose-Maji} and the YOLO11 family \cite{YOLO11-Jocher} optimize OKS, which normalizes residuals by object scale and applies a Gaussian falloff. This is well matched to human pose benchmarks, where the metric rewards detection overlap and ranking rather than coordinate accuracy, but it makes the loss insensitive to exactly the small residuals that dominate PnP error. The tolerance also permits predictions to oscillate around the true corner between frames even for a static gate, injecting temporally correlated noise into the solver. Racing systems that need precise corners have tended to sidestep this objective rather than fix it, recovering corners from segmentation geometry instead of regressing them directly \cite{MonoRace-Mavlab}; for detectors that do regress corners directly, the mismatch between this objective and geometric estimation remains unaddressed.

\subsection{Pose Estimation and Fusion from Gate Detections}

Recovering pose from gate corners is a Perspective-n-Point (PnP) problem, for which efficient and even globally optimal solvers are available \cite{EPnP-Lepetit, AP3P-Ke, SQPnP-Terzakis}. The obstacle in racing is geometric rather than algorithmic: a single gate is a planar target, so its coplanar corners admit a well-known two-fold pose ambiguity and weakly constrain depth, and a homography-based planar solver \cite{IPPE-Collins} is the most that this configuration supports. The conditioning worsens at long range, at low resolution, and when the gate plane is near-parallel to the image plane, precisely the viewing conditions of a gate seen from far down a straight. Fusing corners from several gates at different depths removes the degeneracy, yielding a non-planar, well-conditioned problem in all six degrees of freedom. MonoRace \cite{MonoRace-Mavlab} is the closest prior work in this direction, combining the two nearest visible gates in a single solve, but it is restricted to a small number of gates and corners per gate, leaving most of the visible geometry unused.

High-rate inertial prediction and lower-rate gate corrections are then fused in an error-state EKF \cite{ESKF-Sola}, with detections matched to their map gates by bipartite assignment \cite{Hungarian-Kuhn}. Systems differ in how the gate information enters the filter. ADR-VINS \cite{ADR-VINS-Azhari} removes the explicit solver, feeding raw corner reprojection errors into the filter innovation; this permits updates from as few as two visible corners and replaces random sample consensus (RANSAC) \cite{RANSAC-Fischler} with robust reweighting, but couples detection quality directly to the filter and leaves no interpretable intermediate pose to validate. Perez-Saura et al. \cite{PoseGraph-PerezSaura} instead substitute smoothing for filtering, accumulating gate constraints alongside odometry factors in a pose graph and collapsing the detections between keyframes into a single constraint per landmark to bound graph growth, trading away the bounded-compute, real-time behaviour a racing controller depends on.

Two issues remain specific to deploying such a filter on a racing drone. First, the tens of milliseconds between image capture and pose availability make the correction stale, and applying it uncompensated injects an error proportional to speed. The established treatment, formalized by MSF-EKF \cite{MSF-EKF-Lynen}, buffers the filter state, rolls back to the measurement timestamp, applies the update there, and replays the intervening actions to return to the present; MonoRace \cite{MonoRace-Mavlab} applies the same idea in racing, fusing each update at its image timestamp and propagating the state forward with the subsequent IMU samples.

Second, and largely unaddressed in prior racing work, gate-based updates are intrinsically sparse, arriving only when gates are visible, so corrections after a long gap are necessarily large, and publishing the filter state directly exposes the controller to these discontinuities. Prior systems either do not separate the internal estimate from the controller-facing output or address the split only implicitly: MonoRace \cite{MonoRace-Mavlab} forward-propagates its state for low controller latency but not to absorb the discontinuities of sparse updates, and end-to-end policies fold both into a latent state \cite{SkyDreamer-Mavlab}.
 \section{Methodology}
\label{sec:method}

\begin{figure*}[t]
\centering
\resizebox{\textwidth}{!}{%
\begin{tikzpicture}[
  x=1cm, y=1cm,
  sensor/.style  = {draw, rounded corners=2pt, fill=gray!14,
                    minimum width=1.9cm, minimum height=0.9cm,
                    align=center, font=\footnotesize},
  percep/.style  = {draw, rounded corners=2pt, fill=orange!16,
                    minimum width=2.2cm, minimum height=0.9cm,
                    align=center, font=\footnotesize},
  op/.style      = {draw, rounded corners=2pt, fill=blue!14,
                    minimum width=2.0cm, minimum height=0.9cm,
                    align=center, font=\footnotesize},
  ctrlbox/.style = {draw, rounded corners=2pt, fill=green!15,
                    minimum width=1.8cm, minimum height=0.9cm,
                    align=center, font=\footnotesize},
  arr/.style     = {->, >=Stealth, semithick},
  bus/.style     = {semithick},
]

\node[sensor] (imu) at (0,  0.75) {IMU\\[-2pt]{\tiny $\sim$200\,Hz}};
\node[sensor] (cam) at (0, -0.75) {Camera\\[-2pt]{\tiny monocular RGB}};
\node[sensor] (map) at (0, -2.35) {Gate Map\\[-2pt]{\tiny known circuit}};

\node[percep] (det)  at (3.1, -0.75) {Detection\\[-2pt]{\tiny YOLO11n-pose}};
\node[percep] (asg)  at (5.9, -0.75) {Gate Assignment\\[-2pt]{\tiny IPPE + Hungarian}};
\node[percep] (gpnp) at (8.7, -0.75) {Global PnP\\[-2pt]{\tiny RANSAC + AP3P}};

\node[op] (predict) at (11.9,  0.75) {Predict\\[-2pt]{\tiny 200\,Hz}};
\node[op] (update)  at (11.9, -0.75) {Update\\[-2pt]{\tiny 15--25\,Hz}};

\node[ctrlbox] (ctrl) at (15.2, 0) {Flight\\[-2pt]Controller};

\begin{scope}[on background layer]
  \node[draw=gray!60, dashed, fill=gray!4, rounded corners=5pt,
        fit=(imu)(cam), inner sep=7pt] (sensbg) {};
  \node[draw=orange!50, dashed, fill=orange!4, rounded corners=5pt,
        fit=(det)(asg)(gpnp), inner sep=7pt] (percbg) {};
  \node[draw=blue!55, dotted, thick, fill=blue!3, rounded corners=5pt,
        fit=(predict)(update), inner sep=7pt] (ekfbg) {};
\end{scope}
\node[font=\tiny\itshape, text=gray!70,
      above=0pt of sensbg.north west, anchor=south west] {Sensors};
\node[font=\tiny\itshape, text=orange!70,
      above=0pt of percbg.north west, anchor=south west] {Perception};
\node[font=\tiny\itshape, text=blue!65,
      above=0pt of ekfbg.north west, anchor=south west] {Dual-state EKF};

\draw[arr] (cam.east)  -- (det.west);
\draw[arr] (det)       -- (asg);
\draw[arr] (asg)       -- (gpnp);
\draw[arr] (gpnp.east) -- (update.west);
\node[font=\tiny, above] at (10.35, -0.70) {$\mathbf{z}$};

\draw[arr] (imu.east) -- (predict.west);

\draw[bus] (map.east) -- (5.4, -2.35);
\draw[arr] (5.4, -2.35) -- ([xshift=-0.5cm]asg.south);

\draw[arr] (ekfbg.east) -- (ctrl.west);
\node[font=\tiny, above] at (13.72, 0.04) {200\,Hz};

\draw[arr] (13.72, 0) -- (13.72, -2.35) -- (6.4, -2.35)
           -- ([xshift=0.5cm]asg.south);
\fill (13.72, 0) circle (1.6pt);
\node[font=\tiny, above] at (10.0, -2.35) {pose prior};

\end{tikzpicture}%
}
\vspace{3mm}
\caption{Overview of the localization pipeline. Camera images pass through detection, gate assignment, and global PnP to produce the pose measurement $\mathbf{z}$, which updates the dual-state EKF driven by the IMU. The EKF pose is sent to the flight controller and fed back to gate assignment as a prior.}
\label{fig:system_overview}
\end{figure*}
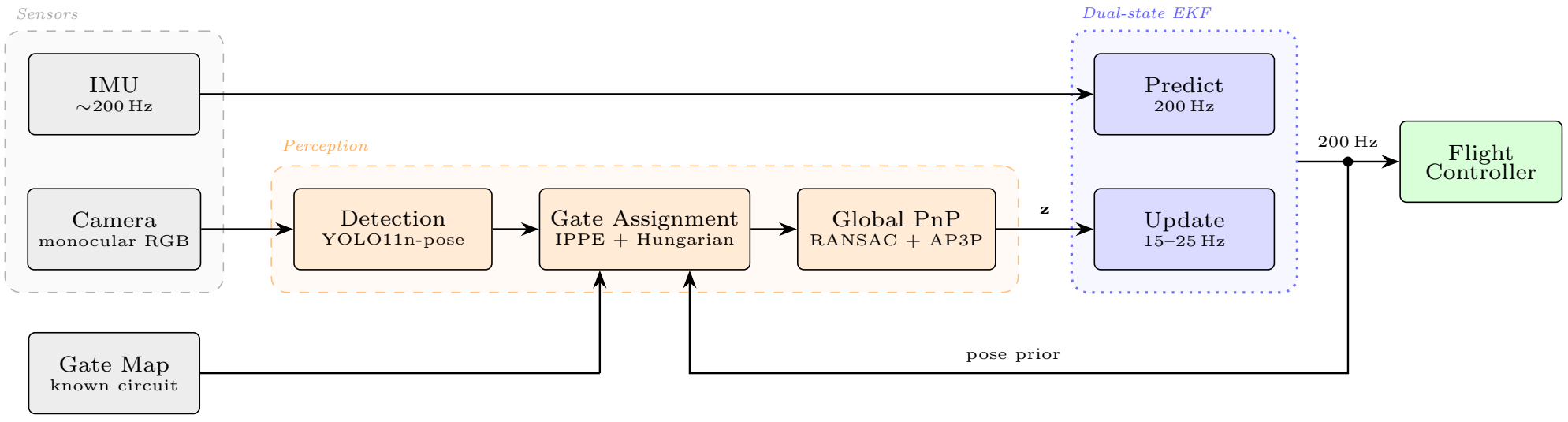

The system estimates the drone's global pose in real time from a monocular rolling-shutter RGB camera and an IMU, with no GPS, depth sensor, or external positioning infrastructure; the racing circuit is assumed known, so gate positions and orientations in the world frame are provided as a prior map. The pipeline, illustrated in Fig.~\ref{fig:system_overview}, runs in three stages:
a lightweight gate corner detector
locates the inner and outer corners of every visible gate; a per-gate PnP solve combined with a Hungarian assignment against the known map feeds a single non-planar global PnP that recovers a precise map-frame pose; and this pose enters a delay-compensated dual-state EKF that fuses it with high-rate IMU prediction and shields the controller from the discontinuities of sparse updates.

\subsection{Problem Formulation and Notation}
\label{sec:problem}

The system takes two sensor streams, a monocular rolling-shutter RGB camera and an IMU, together with a prior map of the circuit that gives the pose of every gate in a fixed world frame. Its output is the drone's global six-degree-of-freedom (6-DOF) pose in that frame, produced in real time. We follow the REP~105 convention~\cite{REP105-Meeussen} for the frame tree, \mbox{earth\,$\rightarrow$\,map\,$\rightarrow$\,odom\,$\rightarrow$\,base}, and write ${}^{A}\mathbf{T}_{B} \in SE(3)$ for the rigid transform of frame $B$ expressed in frame $A$, with $M$, $B$, $C$, and $G$ denoting the map, body (base), camera, and gate frames.

Each IMU sample provides an accelerometer reading $\mathbf{a} \in \mathbb{R}^3$ and a gyroscope reading $\boldsymbol{\omega} \in \mathbb{R}^3$ in the body frame. Both are corrupted by the slowly-varying biases carried in the state and by additive white noise,
\begin{equation}
  \mathbf{a} = \mathbf{a}^{\ast} + \mathbf{b}_a + \mathbf{n}_a, \qquad
  \boldsymbol{\omega} = \boldsymbol{\omega}^{\ast} + \mathbf{b}_\omega + \mathbf{n}_\omega,
  \label{eq:imu_meas}
\end{equation}
where $\mathbf{a}^{\ast}$ and $\boldsymbol{\omega}^{\ast}$ are the true specific force and angular rate, and $\mathbf{n}_a \sim \mathcal{N}(\mathbf{0}, \sigma_a^2 I)$ and $\mathbf{n}_\omega \sim \mathcal{N}(\mathbf{0}, \sigma_\omega^2 I)$ are zero-mean Gaussian noise. The estimator tracks the state
\begin{equation}
  \mathbf{x} =
  \begin{bmatrix}
    \mathbf{p} \\ \mathbf{v} \\ \boldsymbol{\theta} \\ \mathbf{b}_a \\ \mathbf{b}_\omega
  \end{bmatrix} \in \mathbb{R}^{15},
  \label{eq:state}
\end{equation}
where $\mathbf{p} \in \mathbb{R}^3$ is the position in the map frame, $\mathbf{v} \in \mathbb{R}^3$ the linear velocity, $\boldsymbol{\theta} = [\phi,\,\vartheta,\,\psi]^\top$ the roll, pitch, and yaw Euler angles, and $\mathbf{b}_a, \mathbf{b}_\omega \in \mathbb{R}^3$ the accelerometer and gyroscope biases.

\subsection{Precise Gate Detection with Domain Adaptation}
Acquiring labelled gate images from real racing environments is costly and time-consuming; we therefore train the detector entirely on synthetic data. Images are rendered from the known circuit geometry: each gate's 3D model is placed at its map pose and projected into virtual camera frames, over backgrounds taken from real photographs of the racing environment, with randomized artifacts such as motion blur for visual diversity. No real images appear in the training set.

From the real manual flights we draw two disjoint frame sets. The first is a large pool obtained by automatic temporal downsampling across all flights, used unlabelled to drive the domain adaptation. The second is a validation split of fewer than 300 real images, manually curated to cover the hardest cases, partially visible, doubled, and occluded gates, and
labelled for evaluation. The validation frames are held out of the domain-adaptation pool, so no frame is shared and no labelled real image ever enters the detector's training set.

Even with realistic backgrounds and data augmentation, a persistent gap remains between synthetic and real image statistics: lighting conditions, lens characteristics, surface reflections, and compression artifacts differ systematically. A detector trained on purely synthetic data therefore generalizes
poorly to real frames. To close this gap we apply CUT~\cite{CUT-Park}, an image-to-image translation model that learns a mapping from the synthetic domain to the real domain without requiring paired examples. The CUT model is trained exclusively on the downsampled real-flight pool described above, with no additional labelling effort and with the curated validation frames held out. Once trained, the generator is applied to every image in the synthetic training set, producing an adapted copy that retains the original geometry and label annotations but carries real-world appearance statistics.

Adapting the images alone does not produce the strongest detector. We therefore train the deployed detector on both sources combined, concatenating the full synthetic set with its domain-adapted counterpart; this combination is the most accurate of the three training regimes on the held-out real validation set, as the training-data ablation reports (Sec.~\ref{sec:exp_detector}).

Gate detection is performed by YOLO11n-pose, a lightweight pose-estimation variant of the YOLO11 family.
For each detected gate the network outputs a bounding box and up to eight keypoints corresponding to the four inner and four outer corners of the gate frame.
Multiple gates can be detected in a single image, which is essential for the multi-gate global PnP solve described in the next section.

The standard YOLO-Pose training loss uses OKS, a metric that normalizes residuals by the object scale and applies a soft Gaussian falloff, making it relatively insensitive to large spatial errors. For downstream PnP, however, geometric keypoint precision matters more than ranked keypoint confidence. We therefore replace the keypoint regression loss with the mean Euclidean distance over visible keypoints:
\begin{equation}
  \mathcal{L}_{\mathrm{kp}} = \frac{1}{n_{\mathrm{vis}}} \sum_{i \in \mathcal{V}} \left\| \hat{\mathbf{p}}_i - \mathbf{p}_i \right\|_2,
\end{equation}
where $\hat{\mathbf{p}}_i$ and $\mathbf{p}_i$ are the predicted and ground-truth pixel coordinates of keypoint $i$, $\mathcal{V}$ is the set of visible keypoints, and $n_{\mathrm{vis}} = |\mathcal{V}|$. Normalizing by $n_{\mathrm{vis}}$ rather than the total keypoint count prevents the loss from being biased towards instances with fewer visible corners. This change penalizes large deviations uniformly, pushing the network towards predictions that are as geometrically precise as possible.

The keypoint detections produced by this stage are passed directly to the gate assignment and pose estimation step described next.

\subsection{Gate Assignment and Pose Estimation with Global PnP}
This stage turns the gate corners detected above into a single, precise estimate of the drone's pose in the map frame. It proceeds in two moves: a per-gate solve followed by map assignment gives the position and identity of each visible gate, and a single global solve over all assigned corners then recovers the drone pose from the combined multi-gate geometry.

The first step is to estimate
the position of each detected gate relative to the drone's camera via a per-gate PnP solve. The keypoint detections are matched against the known 3D gate geometry, which is coplanar in the gate frame. Images are undistorted previous to detection, so the PnP solve requires no distortion correction. A planar solver is used when at least four keypoints are visible, with a non-planar iterative solver as fallback when more points are available. The result is the 3D position and orientation of each detected gate relative to the camera frame.

Gate assignment then maps each detected gate to its identity in the circuit map. Each per-gate camera-frame position is transformed to the world frame using the current EKF pose estimate. A Hungarian algorithm finds the globally optimal one-to-one matching between this set of candidate world positions and the known 3D map gate locations, minimizing total Euclidean distance in 3D taking into account the distribution of the map. Detections whose nearest map gate exceeds a distance threshold of 1 m are discarded, which rejects spurious matches and keeps the assignment consistent with the current pose estimate. Because the controller actively keeps upcoming gates in the field of view, the estimate stays well within this gate in normal operation, so the drift never grows large enough for correct detections to be rejected.

Each assigned detection immediately yields an estimated drone pose in the map frame:
\begin{equation}
  {}^{M}\mathbf{T}_{B} = {}^{M}\mathbf{T}_{G} \; \bigl({}^{B}\mathbf{T}_{P}\bigr)^{-1},
\end{equation}
where ${}^{M}\mathbf{T}_{G}$ is the assigned map gate pose, and ${}^{B}\mathbf{T}_{P}$ is the per-gate PnP result expressed in the body frame. When multiple gates are visible, the resulting set of poses is fused via information-matrix (inverse-covariance) weighted averaging for position and a variance-weighted circular mean for yaw. This fused pose serves as the initial estimate for the subsequent global PnP step.

The global PnP step refines the pose by combining all assigned 2D keypoint to 3D map-point correspondences into a single solve. RANSAC with the AP3P solver handles residual keypoint errors, and its inliers are refined by iteratively reweighted least squares (IRLS) with a Huber kernel for geometric accuracy. The solve is non-planar because keypoints from multiple gates at different depths are combined: single-gate keypoints are coplanar, making depth ill-conditioned; adding a second gate at a different position breaks this degeneracy and yields a well-conditioned pose in all six degrees of freedom. The output covariance is computed adaptively from the root-mean-square (RMS) reprojection error and the inlier count, so noisier solves are automatically down-weighted by the EKF.

A geometric filter bank operates at two stages to decide whether detections and poses are forwarded to the EKF. Before the global solve, per-gate pre-filters reject detections that fall outside a plausible visibility range or whose yaw is inconsistent with the assigned map gate. After the global solve, the resulting pose is checked for consistency with the current EKF prediction: both position and yaw must remain within bounds. Poses that fail any criterion are discarded entirely; the EKF propagates on IMU alone for that update cycle.

\subsection{Dual-State EKF Estimation}

The drone's global pose is tracked by an EKF over the state $\mathbf{x}$ of \eqref{eq:state}, with orientation represented as Euler angles.

The predict step implements strap-down inertial navigation: at each
IMU measurement
the accelerometer reading is corrected for the estimated bias and for gravity (rotated into the body frame), then integrated into velocity; the gyroscope reading, also bias-corrected, is integrated into orientation. The biases evolve as random walks, so they are estimated jointly with the pose over time. This high-frequency prediction step runs at the IMU output rate, ensuring the filter tracks rapid attitude and velocity changes during aggressive manoeuvres.

The continuous-time dynamics are
\begin{align}
  \dot{\mathbf{p}}          &= \mathbf{v}, \label{eq:ekf_p}\\
  \dot{\mathbf{v}}          &= R(\boldsymbol{\theta})(\mathbf{a} - \mathbf{b}_{a}) - \mathbf{g}, \label{eq:ekf_v}\\
  \dot{\boldsymbol{\theta}} &= \mathbf{J}(\boldsymbol{\theta})(\boldsymbol{\omega} - \mathbf{b}_{\omega}), \label{eq:ekf_theta}\\
  \dot{\mathbf{b}}_{a}      &= \mathbf{0}, \label{eq:ekf_ba}\\
  \dot{\mathbf{b}}_{\omega} &= \mathbf{0}, \label{eq:ekf_bw}
\end{align}
where $R(\boldsymbol{\theta}) \in SO(3)$ is the rotation matrix from body to world frame, $\mathbf{g}$ is the gravity vector in the world frame, and $\mathbf{J}(\boldsymbol{\theta})$ is the Jacobian that maps body-frame angular velocity to Euler angle rates. These equations are integrated numerically at each IMU step using a fourth-order Runge-Kutta (RK4) scheme to obtain $\mathbf{x}_{k+1}$. The covariance is propagated as
\begin{equation}
  P_{k+1} = F_k\,P_k\,F_k^\top + Q_k,
\end{equation}
where $F_k = \partial f / \partial \mathbf{x}\big|_{\mathbf{x}_k}$ is the Jacobian of the RK4-discretized transition and $Q_k \in \mathbb{R}^{15 \times 15}$ is the process noise matrix, encoding random-walk noise on the bias states.

The filter state is initialized at the known podium pose from which the drone starts each run, so the estimator begins already aligned with the map. The IMU biases are calibrated in place rather than assumed from a prior calibration: while the drone sits stationary at this known starting position before takeoff, pose corrections from the map drive the bias estimates from zero towards their true values. Calibrating the biases online from the map keeps the filter independent of any per-unit precalibration, which is especially valuable in racing, where IMUs are swapped between airframes and can shift after crash impacts.

When gates are visible, the global PnP result enters the filter as a full 6-DOF pose measurement at a much lower rate. The measurement covariance is supplied by the PnP stage and scales with the RMS reprojection error and inlier count, so noisier frames are automatically down-weighted. When no gates are visible the filter propagates on IMU alone.

The measurement model extracts the pose-observable part of the state,
\begin{equation}
  h(\mathbf{x}) = \begin{bmatrix} \mathbf{p} \\ \boldsymbol{\theta} \end{bmatrix} \in \mathbb{R}^6,
\end{equation}
so the Jacobian $H = \partial h / \partial \mathbf{x} \in \mathbb{R}^{6 \times 15}$ has identity blocks at the position and orientation columns and zeros elsewhere. Given a global PnP measurement $\mathbf{z} \in \mathbb{R}^6$, the standard EKF update proceeds as
\begin{align}
  \mathbf{y}   &= \mathbf{z} - h(\mathbf{x}_k), \label{eq:ekf_innov}\\
  S            &= H\,P_k\,H^\top + R, \label{eq:ekf_S}\\
  K            &= P_k\,H^\top S^{-1}, \label{eq:ekf_K}\\
  \mathbf{x}_{k+1} &= \mathbf{x}_k + K\,\mathbf{y}, \label{eq:ekf_xup}\\
  P_{k+1}      &= (I - K\,H)\,P_k, \label{eq:ekf_Pup}
\end{align}
where $\mathbf{y}$ is the innovation, $S$ is the innovation covariance, $K$ is the Kalman gain, and $R \in \mathbb{R}^{6 \times 6}$ is the diagonal measurement noise matrix supplied by the global PnP stage with variances that scale with the RMS reprojection error and inlier count. Because the orientation angles are periodic, the orientation part of the innovation $\mathbf{y}$ is wrapped to $(-\pi,\pi]$ relative to the predicted state before the gain is applied, so a measurement near the $\pm\pi$ boundary yields the correct small correction rather than a spurious full-turn one.

\begin{figure}[t]
\centering
\begin{tikzpicture}[
  arr/.style  = {->, >=Stealth, semithick},
  darr/.style = {->, >=Stealth, semithick, dashed},
  tick/.style = {semithick},
  x=1.0cm, y=1.0cm,
]

\def\timg{2.8}
\def\tnow{7.2}
\def\tend{8.3}

\draw[arr, thick] (0, 0) -- (\tend, 0) node[right, font=\small] {$t$};

\foreach \x in {0.4, 0.9, 1.4, 1.9, 2.4, 3.3, 3.8, 4.3, 4.8, 5.3, 5.8, 6.3, 6.8} {
  \draw[tick] (\x, 0) -- (\x, 0.28);
}
\node[font=\scriptsize, text=gray, above] at (1.4, 0.28) {IMU predict};

\filldraw (\timg, 0) circle (2pt);
\node[font=\scriptsize] at (\timg, -0.32) {$t_\text{img}$};
\node[font=\scriptsize] at (\timg, -0.70) {Image captured};

\filldraw (\tnow, 0) circle (2pt);
\node[font=\scriptsize] at (\tnow, -0.32) {$t_\text{now}$};
\node[font=\scriptsize] at (\tnow, -0.70) {PnP arrives};
\node[font=\scriptsize, align=center] at (\tnow, 1.65)
  {$\mathbf{z}$ \\[1pt] stamped $t_\text{img}$};
\draw[arr] (\tnow, 1.10) -- (\tnow, 0.06);

\draw[|<->|, >=Stealth]
  (\timg, -1.20) -- (\tnow, -1.20)
  node[midway, below, font=\scriptsize] {processing delay};

\draw[darr]
  (\tnow, -1.95)
  to[out=210, in=330]
  (\timg, -1.95);
\node[font=\scriptsize, align=center] at (5.0, -3.10)
  {(1) roll back state and covariance to $t_\text{img}$};

\node[draw, rounded corners=2pt, fill=blue!8,
      font=\scriptsize, align=center,
      minimum width=1.5cm, minimum height=0.5cm]
  (upd) at (\timg, -3.95)
  {(2) EKF update};

\draw[arr] (upd.east) -- (\tnow, -3.95);
\node[font=\scriptsize, align=center] at (5.35, -4.55)
  {(3) replay buffered IMU predicts};

\end{tikzpicture}
\caption{Delay compensation timeline. The measurement of an image captured at $t_\text{img}$ arrives at $t_\text{now}$; the filter (1) rolls back to $t_\text{img}$, (2) applies the update, and (3) replays the buffered IMU predictions.}
\label{fig:delay_timeline}
\end{figure}
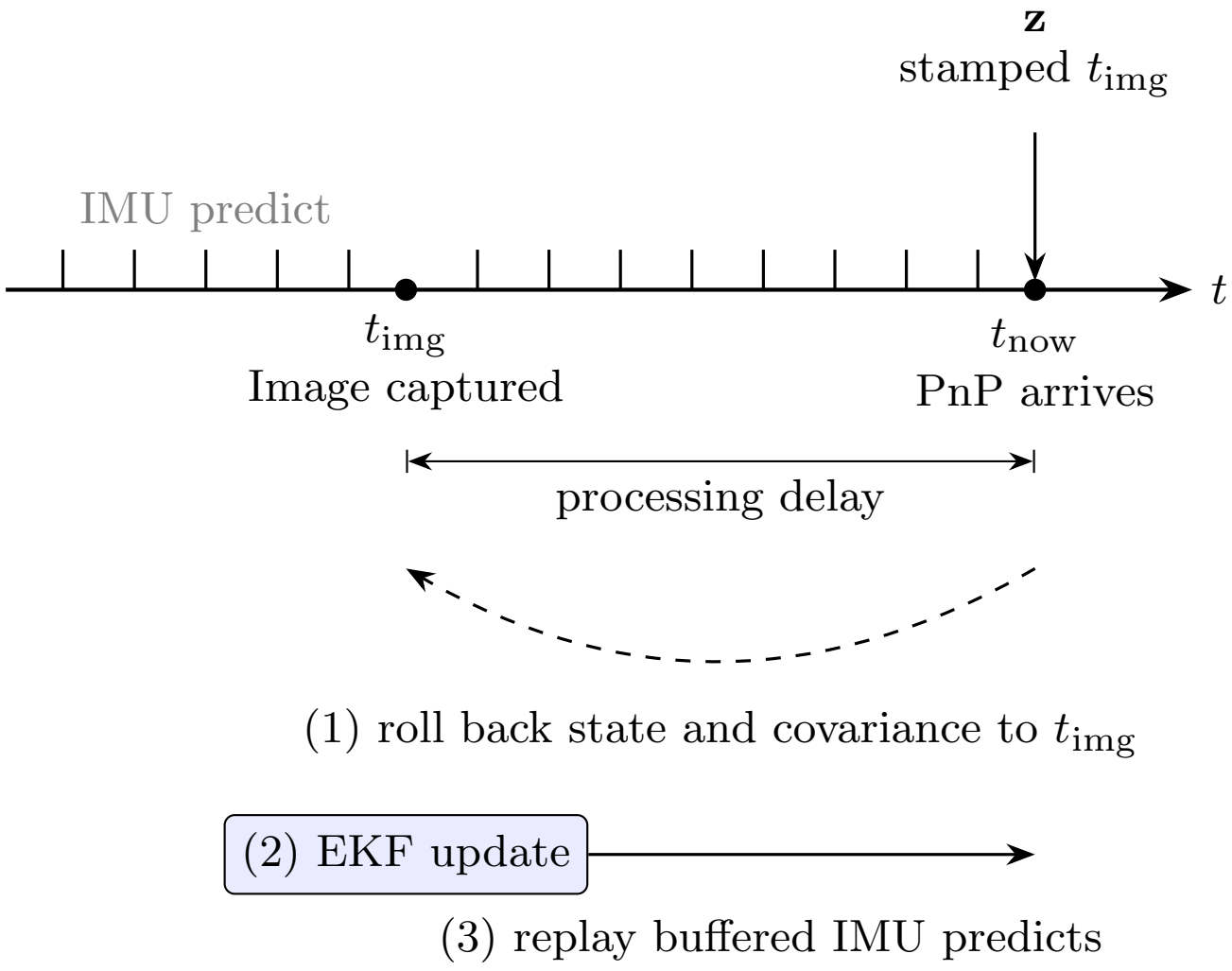

Gate corrections are asynchronous: each becomes available only after its image was captured and processed, so it reflects a past state rather than the present one. In competition this gap reaches 85 ms. A measurement stamped $t_\mathrm{img}$ is only valid for the state at that instant, so applying it on arrival would inject an error proportional to the distance travelled during the delay. The filter therefore keeps a buffer of the actions applied to the state, with the state and covariance snapshot preceding them. When a measurement arrives, the filter restores its state and covariance to $t_\mathrm{img}$, applies the update there, and replays every buffered action newer than the measurement to propagate the corrected estimate to the present (Fig.~\ref{fig:delay_timeline}). Because global PnP is the only update source, the buffer holds only IMU predictions, so the replay reduces to re-integrating the buffered inertial samples, at a cost bounded by the delay window. Applying the update where the measurement is valid propagates the process noise over the delay window after the correction rather than folding it in, so the covariance stays consistent.

The map-to-base pose the EKF tracks is split so that the discontinuities of sparse updates are confined to a single, slowly-varying part of the transform tree, kept away from the fast motion the controller follows. Following the REP~105 frame tree introduced above, the estimator factors it into an odom-to-base transform, advanced by every IMU prediction and carrying the drone's fast dead-reckoned motion, and a map-to-odom transform, moved by the global-PnP updates and anchoring the drifting odometry to the map. Every discrete correction therefore appears in map-to-odom alone, the only part that jumps when an update arrives after a long visibility gap.

\begin{figure*}[t]
\centering
\resizebox{\textwidth}{!}{%
\begin{tikzpicture}[
  node distance = 0.5cm and 1.0cm,
  sensor/.style  = {draw, rounded corners=2pt, fill=gray!14,
                    minimum width=1.7cm, minimum height=0.7cm,
                    align=center, font=\small},
  op/.style      = {draw, rounded corners=2pt, fill=blue!10,
                    minimum width=1.7cm, minimum height=0.7cm,
                    align=center, font=\small},
  statebox/.style= {draw, rounded corners=2pt, fill=blue!18,
                    minimum width=2.1cm, minimum height=1.5cm,
                    align=center, font=\small},
  blendbox/.style= {draw, rounded corners=2pt, fill=purple!12,
                    minimum width=1.8cm, minimum height=0.7cm,
                    align=center, font=\small},
  extbox/.style  = {draw, rounded corners=2pt, fill=purple!20,
                    minimum width=1.8cm, minimum height=0.7cm,
                    align=center, font=\small},
  ctrlbox/.style = {draw, rounded corners=2pt, fill=green!15,
                    minimum width=1.8cm, minimum height=0.7cm,
                    align=center, font=\small},
  arr/.style     = {->, >=Stealth, semithick},
]

\node[sensor] (imu) {IMU\\[-2pt]{\scriptsize $\sim$200\,Hz}};
\node[sensor, fill=orange!16, below=0.7cm of imu] (pnp)
    {Global PnP\\[-2pt]{\scriptsize 15--25\,Hz}};

\node[op, right=1.4cm of imu]  (predict) {Predict};
\node[op, right=1.4cm of pnp]  (update)  {Update};

\node[statebox] (internal) at
    ($(predict.east)!0.5!(update.east) + (1.6, 0)$)
    {Internal\\EKF State\\[2pt]{\scriptsize $\mathbf{x}\in\mathbb{R}^{15}$}\\[-1pt]
     {\scriptsize $[\mathbf{p},\mathbf{v},\boldsymbol{\theta},\mathbf{b}_a,\mathbf{b}_\omega]$}};

\begin{scope}[on background layer]
  \node[draw=blue!45, dashed, fill=blue!3, rounded corners=5pt,
        fit=(predict)(update)(internal),
        inner sep=7pt] (ekfbg) {};
\end{scope}
\node[font=\scriptsize\itshape, text=blue!65,
      above=0pt of ekfbg.north west, anchor=south west] {Internal EKF};

\node[blendbox, right=1.4cm of internal] (blend)
    {Alpha\\[-2pt]Blending\\[-2pt]{\scriptsize $\alpha = 0.1$}};
\node[extbox,   right=0.9cm of blend]    (ext)
    {External\\[-2pt]State\\[-2pt]{\scriptsize $\sim$200\,Hz}};
\node[ctrlbox,  right=0.9cm of ext]      (ctrl)   {Flight\\[-2pt]Controller};

\node[minimum size=0pt, inner sep=0pt]
    (outfeedanchor) at ([yshift=-0.45cm]ext.south) {};

\begin{scope}[on background layer]
  \node[draw=purple!45, dashed, fill=purple!3, rounded corners=5pt,
        fit=(blend)(ext)(outfeedanchor),
        inner sep=7pt] (outbg) {};
\end{scope}
\node[font=\scriptsize\itshape, text=purple!65,
      above=0pt of outbg.north west, anchor=south west] {Output Smoothing};

\draw[arr] (imu) -- (predict);
\draw[arr] (pnp) -- (update);

\draw[arr] (predict.east) -- ([yshift= 0.3cm]internal.west);
\draw[arr] (update.east)  -- ([yshift=-0.3cm]internal.west);

\draw[arr] (internal.east) -- (blend.west);
\draw[arr] (blend) -- (ext);
\draw[arr] (ext)   -- (ctrl);

\draw[arr] (ext.south) -- (outfeedanchor) -| (blend.south);

\end{tikzpicture}%
}
\vspace{3mm}
\caption{Dual-state architecture. IMU predictions and global PnP updates drive the internal EKF state, which the output smoothing alpha-blends into the external state sent to the flight controller.}
\label{fig:dual_state}
\end{figure*}
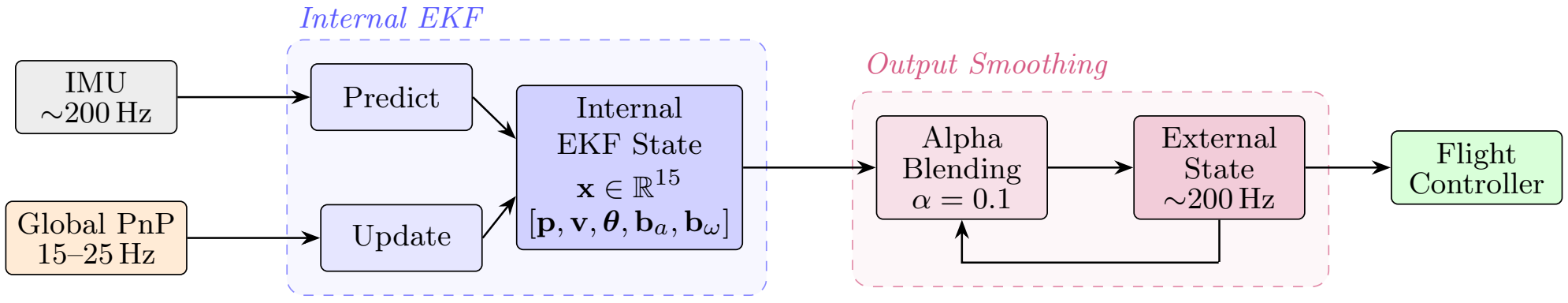

Even an optimally tuned filter still steps its estimate discontinuously when a large correction lands after a long visibility gap; the Kalman gain sets how much of that correction is applied, but not how abruptly the controller sees it. To keep these steps out of the control loop without re-filtering the estimate itself, the controller-facing output smooths the map-to-odom correction transform only, not the full state. Denoting the translation, rotation, and velocity of the map-to-odom correction by $\mathbf{t}$, $\mathbf{q}$, and $\mathbf{v}$, the smoothed values $(\cdot)^{s}$ track the raw ones through a first-order filter,
\begin{equation}
\begin{aligned}
  \mathbf{t}^{s}_k &= (1-\alpha)\,\mathbf{t}^{s}_{k-1} + \alpha\,\mathbf{t}_k, \\
  \mathbf{v}^{s}_k &= (1-\alpha)\,\mathbf{v}^{s}_{k-1} + \alpha\,\mathbf{v}_k, \\
  \mathbf{q}^{s}_k &= \operatorname{slerp}(\mathbf{q}^{s}_{k-1},\, \mathbf{q}_k,\, \alpha),
\end{aligned}
  \label{eq:ext_smoothing}
\end{equation}
where $\alpha$ is the blend weight on the incoming raw correction; with a small value $\alpha = 0.1$ the translation and velocity are blended linearly and the rotation by spherical linear interpolation, so each large correction is spread across several output cycles rather than applied instantaneously. The pose sent to the controller is the smoothed map-to-odom composed with the raw odom-to-base (Fig.~\ref{fig:dual_state}), and its velocity substitutes the smoothed correction velocity for the raw one. Only the low-rate map anchor is filtered while the fast dead-reckoned motion passes through unaltered, so the smoothing decouples estimation accuracy from controller stability without lagging the tracked dynamics.

\subsection{Use of Large Language Models}

Claude Sonnet and Claude Opus (Anthropic) were used to review the manuscript and to find and fix bugs in the software. Most of the code was written by hand by the authors, who take full responsibility for the content of the manuscript and the software.

  \section{Experiments}

We evaluate the system along two complementary axes: component studies isolate the front-end contributions, and system studies evaluate the assembled pipeline end to end, culminating in the onboard A2RL competition run.

\subsection{Experimental Setup}
\label{sec:exp_setup}

We evaluate in two settings. The first is the public TII drone-racing dataset, replayed offline so detection quality can be varied while the rest of the pipeline is held fixed, with motion-capture ground truth for quantitative accuracy. The second is the \textbf{A2RL competition}, where the full pipeline ran onboard and in real time. All experiments, the offline dataset replays and the live competition alike, run on the same onboard NVIDIA Jetson Orin NX, so both the reported accuracy and the timing figures (Sec.~\ref{sec:exp_system}) reflect the deployed hardware.

\textbf{Dataset.} We use the drone-racing dataset of Bosello et al.~\cite{RATM-Dataset-Bosello}, a fully annotated set of high-speed autonomous and piloted flights across three layouts, \emph{ellipse}, \emph{lemniscate}, and \emph{trackRATM}. We use the piloted flights, because the autonomous runs occasionally leave all gates out of view, which our system requires as its only global reference, and take two per layout (\emph{01p}/\emph{02p} on the ellipse, \emph{07p}/\emph{08p} on the lemniscate, \emph{14p}/\emph{15p} on trackRATM); the ellipse and lemniscate have four gates each, trackRATM seven. Ground truth is provided by a 32-camera Qualisys motion-capture system that tracks both the drone pose and the gate corners at 275\,Hz; the dataset reports no numerical accuracy figure, but a motion-capture system of this scale provides a highly accurate reference. Images are recorded at $640\times480$ and 120\,Hz and the IMU at 500\,Hz; we resize every frame to $640\times640$ before the detector and run the EKF prediction on the 500\,Hz IMU.

\textbf{Dataset calibration.} The intrinsics provided with the dataset are unreliable: reprojecting the mocap-tracked gate corners exposes systematic image-plane offsets. We refined them with OpenVINS online calibration, which measurably reduced both the reprojection offset and the odometry error: the OpenVINS absolute trajectory error dropped from 4.723 to 1.354\,m on the ellipse (whose calibration the lemniscate shares) and from 11.327 to 6.501\,m on trackRATM; we adopt this refined calibration for all visual-inertial and SLAM baselines. A residual offset nonetheless remains, too large for a precise PnP solve on the real images. To evaluate the localization pipeline (assignment, global PnP, and EKF) independently of this artifact, on the TII sequences we drive it with keypoints obtained by reprojecting the ground-truth gate corners through a fixed pinhole model consistent between projection and solving, so intrinsic calibration cancels out of the loop; we then inject keypoint noise and the measured pipeline delay to emulate realistic detection, with $\sigma \approx 1$--$2$\,px matching our detector's measured error (Sec.~\ref{sec:exp_detector}). The full detector-in-the-loop system, real camera and calibration included, is validated end-to-end onboard at the competition.

\begin{figure}[t]
  \centering
  \includegraphics[width=\linewidth]{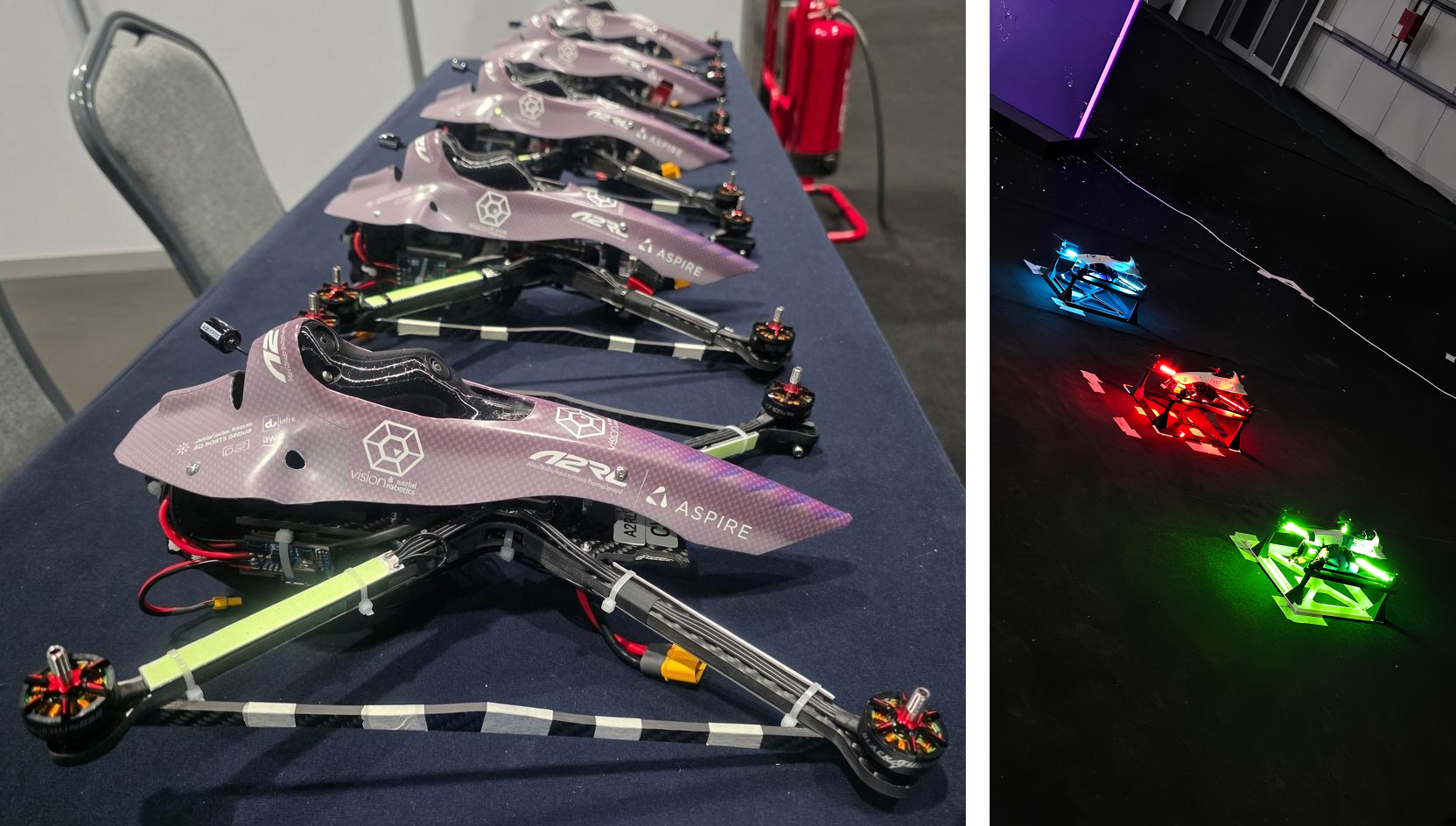}
  \caption{The A2RL racing platform. Left: the quadrotors used in the competition. Right: drones on their launch stands, lit in team colours, prepared to start a multi-drone race.}
  \label{fig:drone}
\end{figure}

\textbf{Competition.} The A2RL competition, in Abu Dhabi, provides \emph{no} external ground truth, by design, to preserve the difficulty of racing in an uninstrumented arena; those flights are assessed by lap completion and timing and by the internal consistency of the estimate, and we analyse the recorded rosbags. The stack runs onboard the Jetson Orin NX (16\,GB) under ROS\,2 Humble, with an Arducam IMX219 rolling-shutter camera driven at $1640\times1232$ and 60\,Hz, likewise resized to $640\times640$, and an MPU6000 IMU providing prediction at 200\,Hz; gate-based global PnP updates arrive at 15--25\,Hz depending on how many gates are in view along the circuit. The onboard software is built on the open-source Aerostack2 framework~\cite{Aerostack2-FernandezCortizas}: the interface to the flight controller, the controller, and the state estimation, including the dual-state EKF, run as Aerostack2 behaviours and plugins. Fig.~\ref{fig:drone} shows the competition drones and the start of a multi-drone race.

\textbf{Baselines.} We compare against representative baselines spanning the paradigms of Sec.~\ref{sec:related}: raw strap-down IMU integration, learned inertial odometry (AirIO~\cite{AirIO-Qiu}), filter- and optimization-based VIO (OpenVINS~\cite{OpenVINS-Geneva}, VINS-Mono~\cite{VINS-Mono-Qin}), visual SLAM (ORB-SLAM3~\cite{ORB-SLAM-3-Campos}), and gate-based estimators (the pose-graph of Perez-Saura et al.~\cite{PoseGraph-PerezSaura} and ADR-VINS~\cite{ADR-VINS-Azhari}). We include a method when it was either already evaluated on this dataset or provides open code we could run on it directly, and when it operates onboard in real time, as ours does, so that every entry reflects a fair, real-time, onboard evaluation on the same sequences.

\textbf{Metrics.} On the dataset sequences, localization accuracy is reported as the absolute trajectory error (ATE), the 3D position error against the reference over the full flight (all laps, not a single lap) and without trajectory alignment; ATE captures the accumulated drift a map-referenced localizer must keep bounded. As a check of local consistency we also report the relative pose error (RPE), the position error over a 1\,m ground-truth arc-length window. Both are reported as root-mean-square error (RMSE) in metres. Unless noted otherwise, accuracy results are the mean over the two piloted flights of each layout, which agree to within roughly 0.01\,m ATE; the degradation study instead uses the first flight of each layout. Experiment-specific metrics (keypoint pixel error, per-measurement PnP error, per-sample step magnitude, and per-stage runtime) are introduced with their experiments below.

\textbf{Experiments.} We report five studies, in pipeline order. The \emph{detector} study (Sec.~\ref{sec:exp_detector}) asks whether the Euclidean keypoint loss improves geometric corner precision over the default OKS objective at equal detection quality, and how the domain-adaptation training data affects pose accuracy; it is measured on the held-out real validation set by detection precision, recall, and F1, keypoint error in pixels, and pose mAP. The \emph{PnP} study (Sec.~\ref{sec:exp_pnp}) isolates the multi-gate global solve against a single-gate solve, both as raw per-measurement 3D position error against the reference and as full-system trajectory error when each variant drives the EKF. The \emph{accuracy} study (Sec.~\ref{sec:exp_comparison}) places the full system against the baselines above, as ATE and, for our system, the full 6-DOF error and RPE. The \emph{degradation} study (Sec.~\ref{sec:degradation_study}) sweeps detection rate, keypoint noise, and measurement delay over all their combinations on one flight per track, reporting the distribution of per-sample 3D position error. The \emph{system} study (Sec.~\ref{sec:exp_system}) evaluates the deployed pipeline onboard at the competition: the dual-state estimator's suppression of controller-facing jumps, the outcome of the full race runs, and the onboard per-stage runtime.

\subsection{Gate Detection: Custom vs.\ Default YOLO-Pose}
\label{sec:exp_detector}

\begin{figure}[t]
  \centering
  \includegraphics[width=\linewidth]{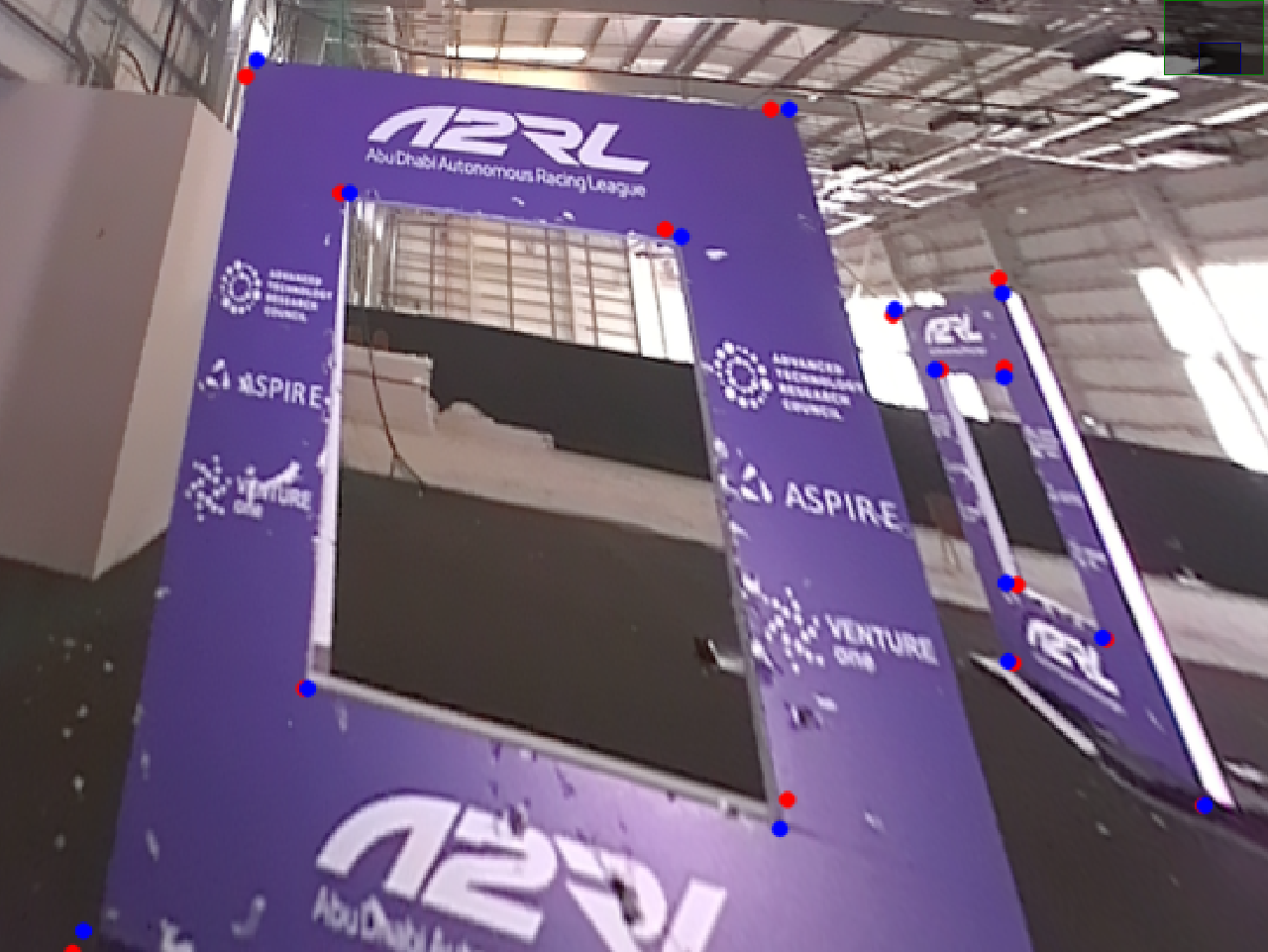}
  \caption{Gate-corner keypoint predictions on a held-out real validation frame: default OKS-loss YOLO11n-pose (red) and our Euclidean-loss variant (blue).}
  \label{fig:model_comparison}
\end{figure}

We compare our Euclidean-loss YOLO11n-pose against the identical architecture trained with the default OKS objective, both on the held-out real validation set (70 images, 270 gate instances, around 1{,}500 visible corner keypoints). As object detectors the two are essentially equivalent, with precision, recall, and F1 within a percentage point (Table~\ref{tab:detector}), so changing the keypoint objective neither degrades detection nor inflates false positives. The difference is in keypoint localization, which is what the downstream PnP depends on: our loss lowers the mean corner error from 2.30 to 1.72\,px and the median from 1.86 to 1.27\,px (reductions of 25\% and 32\%) and tightens the tail (95th percentile from 5.74 to 4.80\,px). A cluster bootstrap over the 70 images, resampling whole frames to respect the correlation between corners of the same image, confirms significance: the mean drops by 0.58\,px (95\% confidence interval $[0.46, 0.71]$) and the median by 0.59\,px (95\% confidence interval $[0.48, 0.72]$), present in every resample. Fig.~\ref{fig:model_comparison} shows a representative frame with the predicted corners of both models, run on the same detections, overlaid.

The improvement is consistent across all eight corners, from 2.0--2.6\,px down to 1.5--1.9\,px, with the inner corners, which anchor the per-gate planar solve, both the most precise and the most improved. This is the geometric precision that makes the solves in the following sections viable, and it complements the training-data ablation of Table~\ref{tab:domain_ablation}, which holds the loss fixed and varies the data.

\begin{table}[t]
  \centering
  \caption{Detector comparison on the held-out real validation set: default OKS loss vs.\ our Euclidean keypoint loss, same YOLO11n-pose architecture. Detection precision (P), recall (R), and F1; keypoint error in pixels (mean, median, and 95th percentile P95; lower is better). Best values in bold.}
  \label{tab:detector}
  \setlength{\tabcolsep}{4pt}
  \begin{tabular*}{\textwidth}{@{\extracolsep{\fill}}lcccccc}
    \toprule
    & \multicolumn{3}{c}{Detection} & \multicolumn{3}{c}{Keypoint err.\ (px)} \\
    \cmidrule(lr){2-4}\cmidrule(lr){5-7}
    Loss & P & R & F1 & Mean & Median & P95 \\
    \midrule
    Default (OKS)    & \textbf{0.943} & 0.926 & 0.935 & 2.300 & 1.856 & 5.739 \\
    Euclidean (ours) & 0.938 & \textbf{0.948} & \textbf{0.943} & \textbf{1.721} & \textbf{1.266} & \textbf{4.796} \\
    \bottomrule
  \end{tabular*}
\end{table}

\begin{table}[t]
  \centering
  \caption{Detector pose accuracy on the held-out real validation set for the three training-data regimes (Sec.~\ref{sec:method}), with the Euclidean keypoint loss. Best values in bold.}
  \label{tab:domain_ablation}
  \begin{tabular*}{\textwidth}{@{\extracolsep{\fill}}lcc}
    \toprule
    Training data & mAP50 (pose) & mAP50-95 (pose) \\
    \midrule
    Synthetic only             & 0.822          & 0.689 \\
    Adapted only               & 0.836          & 0.743 \\
    Synthetic + Adapted (ours) & \textbf{0.901} & \textbf{0.836} \\
    \bottomrule
  \end{tabular*}
\end{table}

\subsection{Pose Estimation: Global vs.\ Per-Gate PnP}
\label{sec:exp_pnp}

We compare the single-gate solve against the joint global solve over all correspondences, first as the raw per-measurement error against the motion-capture reference and then in the closed loop.

Table~\ref{tab:pnp_accuracy} reports the per-measurement error, computed on noiseless reprojected corners to isolate the solver and the gate geometry from detection noise. The global solve roughly halves the single-gate error on every track (mean 0.085--0.130\,m vs.\ 0.153--0.253\,m). The improvement comes from the joint non-planar solve, where corners from gates at different depths constrain all six degrees of freedom together, whereas a single planar gate leaves depth weakly conditioned.

\begin{table}[t]
  \centering
  \caption{PnP measurement error (3D position, metres) against the motion-capture reference for the single-gate and global multi-gate solves, on noiseless ($\sigma{=}0$) reprojected corners. Best per track in bold.}
  \label{tab:pnp_accuracy}
  \setlength{\tabcolsep}{4pt}
  \begin{tabular*}{\textwidth}{@{\extracolsep{\fill}}llcccc}
    \toprule
    Track & Solve & Mean & Median & RMSE & Max \\
    \midrule
    \multirow{2}{*}{Ellipse}
      & Single       & 0.173 & 0.182 & 0.204 & 2.073 \\
      & Global (ours)& \textbf{0.090} & \textbf{0.079} & \textbf{0.107} & \textbf{0.356} \\
    \midrule
    \multirow{2}{*}{Lemniscate}
      & Single       & 0.153 & 0.138 & 0.196 & 1.935 \\
      & Global (ours)& \textbf{0.085} & \textbf{0.074} & \textbf{0.103} & \textbf{1.918} \\
    \midrule
    \multirow{2}{*}{trackRATM}
      & Single       & 0.253 & 0.203 & 0.300 & 1.627 \\
      & Global (ours)& \textbf{0.130} & \textbf{0.115} & \textbf{0.154} & \textbf{0.527} \\
    \bottomrule
  \end{tabular*}
\end{table}

The measurement gain matters less than its effect on the closed loop. Table~\ref{tab:pnp_system} shows the full-system trajectory error when each variant drives the EKF. With single-gate updates the filter completes only the ellipse; on the lemniscate and trackRATM it diverges and fails to produce a trajectory, because the planar depth ambiguity injects errors the filter cannot recover from once the drone leaves the region where the gates are well conditioned. The global solve completes all three tracks and, on the ellipse, cuts the error to roughly a third of the single-gate value (0.113 vs.\ 0.346\,m ATE RMSE); these global-PnP rows, evaluated at the realistic operating point ($\sigma{=}2$\,px, 85\,ms delay), are the full-system results reported in Tables~\ref{tab:comparison} and~\ref{tab:full_accuracy}, and this is the configuration used everywhere else in the paper.

\begin{table}[t]
  \centering
  \caption{Full-system trajectory error (ATE and RPE RMSE, metres) with single-gate or global PnP updates, at $\sigma{=}2$\,px keypoint noise, 85\,ms delay, and a 1\,m assignment gate. Global rows are the mean over two piloted flights per layout. ``--'': did not complete. Best per track in bold.}
  \label{tab:pnp_system}
  \setlength{\tabcolsep}{4pt}
  \begin{tabular*}{\textwidth}{@{\extracolsep{\fill}}llcc}
    \toprule
    Track & Solve & ATE RMSE & RPE RMSE \\
    \midrule
    \multirow{2}{*}{Ellipse}
      & Single        & 0.346 & 0.121 \\
      & Global (ours) & \textbf{0.113} & \textbf{0.085} \\
    \midrule
    \multirow{2}{*}{Lemniscate}
      & Single        & -- & -- \\
      & Global (ours) & \textbf{0.120} & \textbf{0.100} \\
    \midrule
    \multirow{2}{*}{trackRATM}
      & Single        & -- & -- \\
      & Global (ours) & \textbf{0.203} & \textbf{0.079} \\
    \bottomrule
  \end{tabular*}
\end{table}

\subsection{Localization Accuracy vs.\ Prior Methods}
\label{sec:exp_comparison}

We evaluate the full system against the baselines of Sec.~\ref{sec:exp_setup} on the three tracks, measuring the absolute trajectory error (ATE), which exposes accumulated drift (Table~\ref{tab:comparison}).

Raw IMU integration diverges over the full flight, accumulating hundreds of metres with no global reference to arrest it. Learned inertial odometry and VIO bound the drift far better but still accumulate metres to tens of metres, having no absolute reference and losing feature tracks under the motion blur of high-speed flight. Our gate-based global updates hold the error at 0.11--0.12\,m on the ellipse and lemniscate and 0.20\,m on trackRATM, while requiring no continuous feature tracking. This is not a like-for-like win over the odometry and VIO baselines: they estimate motion incrementally and never close the loop against known elements, so they have no absolute reference to arrest the drift accumulated over the full multi-lap flight, a structural disadvantage for this particular application. We report them to convey the magnitude of drift that a known gate map removes, not as a head-to-head ranking.

The two gate-based estimators, Perez-Saura et al.\ and ADR-VINS, are the closest, reaching decimetre-level error by sharing an absolute reference; our method is on par with the strongest of them, leading on the ellipse and lemniscate and matching ADR-VINS within noise on trackRATM (0.203 vs.\ 0.200\,m). We do not rank them further, as the sequences and evaluation setups differ across papers (see the notes to Table~\ref{tab:comparison}). Our formulation also retains an interpretable intermediate pose that the tightly-coupled ADR-VINS discards, and it is validated onboard in competition (Sec.~\ref{sec:exp_system}). Table~\ref{tab:full_accuracy} reports the complete 6-DOF accuracy: alongside the decimetre position error, yaw error stays near or below $1.1^\circ$ RMSE on the ellipse and lemniscate and $2.7^\circ$ on the more aggressive trackRATM.

Our estimate is also locally consistent: its relative pose error over a 1\,m window is 0.085, 0.100, and 0.079\,m on the ellipse, lemniscate, and trackRATM, so the sparse gate-based updates do not trade local smoothness for absolute accuracy. The VIO baselines we ran show a mixed local picture: OpenVINS stays locally consistent (1\,m-window RPE RMSE 0.27, 0.50, and 0.34\,m), so its large ATE is dominated by slowly accumulated global drift that a fixed map reference removes; VINS-Mono, by contrast, degrades even locally (RPE RMSE 4.95, 4.00, and 4.00\,m), its monocular front-end losing feature tracks under the high-speed motion and blur. Neither approaches the local consistency of our gate-based estimate.

The visual SLAM baseline, ORB-SLAM3~\cite{ORB-SLAM-3-Campos} in monocular-inertial mode, completed inertial initialization on only the ellipse, the least aggressive of the three tracks. The lemniscate and trackRATM recordings begin with immediate high-rate motion and contain no gentle hand-held initialization phase before takeoff, so its visual-inertial initialization never converged and no trajectory was produced, which is why both are marked ``--'' in Table~\ref{tab:comparison}. Even on the ellipse its absolute error is large (ATE RMSE 5.52\,m), yet its relative pose error over the same 1\,m window is far smaller at 0.57\,m: the tracking is locally consistent, but once the monocular scale and gravity are resolved the estimate jumps to its converged absolute pose and retains a large global offset that no map reference is present to correct. A dedicated pre-flight initialization manoeuvre would likely aid convergence, but even where the system does initialize, the accumulated drift is not appreciably corrected without an absolute reference, which is precisely the role the gate-based updates play.

\begin{table}[t]
  \centering
  \caption{Localization accuracy against the motion-capture reference (ATE RMSE over the full flight, metres; lower is better). Bold marks the per-column best, not a like-for-like ranking: our values use reprojected ground-truth corners while the baselines run on the real images (Sec.~\ref{sec:exp_setup}), and evaluation setups differ across papers. Our values are the mean over two piloted flights per layout. ``--'': not reported, or for ORB-SLAM3, initialization did not converge. $^\dagger$Best-configuration mean$\pm$std (not RMSE), ellipse and lemniscate only. $^\ddagger$Mean ATE RMSE over the evaluated sequences; trackRATM entries are autonomous flights.}
  \label{tab:comparison}
  \footnotesize
  \setlength{\tabcolsep}{4pt}
  \begin{tabular*}{\textwidth}{@{\extracolsep{\fill}}lccc}
    \toprule
    Method & \multicolumn{3}{c}{ATE RMSE (m)} \\
    \cmidrule(lr){2-4}
     & Ellipse & Lemn. & trackRATM \\
    \midrule
    \multicolumn{4}{@{}l}{\textit{Inertial}} \\
    Raw IMU integration                & 1239.035 & 1663.001 & 410.979 \\
    AirIO~\cite{AirIO-Qiu}             & 6.575 & 22.396 & 11.760 \\
    \midrule
    \multicolumn{4}{@{}l}{\textit{Visual-inertial odometry}} \\
    OpenVINS~\cite{OpenVINS-Geneva}    & 1.354 & 3.280 & 6.501 \\
    VINS-Mono~\cite{VINS-Mono-Qin}     & 9.925 & 8.162 & 10.880 \\
    \midrule
    \multicolumn{4}{@{}l}{\textit{Visual SLAM}} \\
    ORB-SLAM3~\cite{ORB-SLAM-3-Campos} & 5.523 & -- & -- \\
    \midrule
    \multicolumn{4}{@{}l}{\textit{Gate-based}} \\
    Perez-Saura et al.~\cite{PoseGraph-PerezSaura} & 0.412$^\dagger$ & 0.327$^\dagger$ & -- \\
    ADR-VINS~\cite{ADR-VINS-Azhari}     & 0.132$^\ddagger$ & 0.127$^\ddagger$ & \textbf{0.200}$^\ddagger$ \\
    \textbf{Ours}                      & \textbf{0.113} & \textbf{0.120} & 0.203 \\
    \bottomrule
  \end{tabular*}
\end{table}

\begin{table}[t]
  \centering
  \caption{Full-system localization accuracy at $\sigma{=}2$\,px keypoint noise, 85\,ms delay, and a 1\,m assignment gate (mean\,$\pm$\,std over two piloted flights per layout). Position ATE and 1\,m-window RPE in metres, yaw error in degrees; MAE is the mean absolute error.}
  \label{tab:full_accuracy}
  \setlength{\tabcolsep}{4pt}
  \scriptsize
  \begin{tabular*}{\textwidth}{@{\extracolsep{\fill}}lcccc}
    \toprule
    & ATE (m) & \multicolumn{2}{c}{Yaw (deg)} & RPE (m) \\
    \cmidrule(lr){2-2}\cmidrule(lr){3-4}\cmidrule(lr){5-5}
    Track & RMSE & RMSE & MAE & RMSE \\
    \midrule
    Ellipse    & $0.113 \pm 0.004$ & $0.80 \pm 0.09$ & $0.63 \pm 0.08$ & $0.085 \pm 0.008$ \\
    Lemniscate & $0.120 \pm 0.012$ & $1.12 \pm 0.02$ & $0.89 \pm 0.02$ & $0.100 \pm 0.006$ \\
    trackRATM  & $0.203 \pm 0.007$ & $2.75 \pm 0.44$ & $1.79 \pm 0.09$ & $0.079 \pm 0.006$ \\
    \bottomrule
  \end{tabular*}
\end{table}

\subsection{Detection Degradation Study}
\label{sec:degradation_study}

To evaluate the system's robustness to degraded detections, we ran a controlled study on the same three sequences (Sec.~\ref{sec:exp_setup}), one per circuit layout: flight-01p-ellipse, flight-07p-lemniscate, and flight-14p-trackRATM. Each sequence was replayed offline while independently varying three factors that govern the quality of the global PnP measurements supplied to the EKF: (i) the detection rate, by sub-sampling the reprojected ground-truth corners at 120, 60, 30, and 15\,Hz; (ii) the detection noise, by adding zero-mean Gaussian noise with $\sigma \in \{0, 1, 2, 4\}$\,px independently to each keypoint, where $\sigma \approx 1$--$2$\,px matches our detector's measured error (Table~\ref{tab:detector}) and thus represents the realistic operating point rather than a worst case; and (iii) the measurement delay, set to either the minimum pipeline delay (approximately 12\,ms, dominated by the PnP solves) or 85\,ms, the maximum observed during the live competition. All $4 \times 4 \times 2 = 32$ combinations were evaluated on each circuit, for a total of 96 configurations.

\begin{figure*}[htbp]
  \centering
  \includegraphics{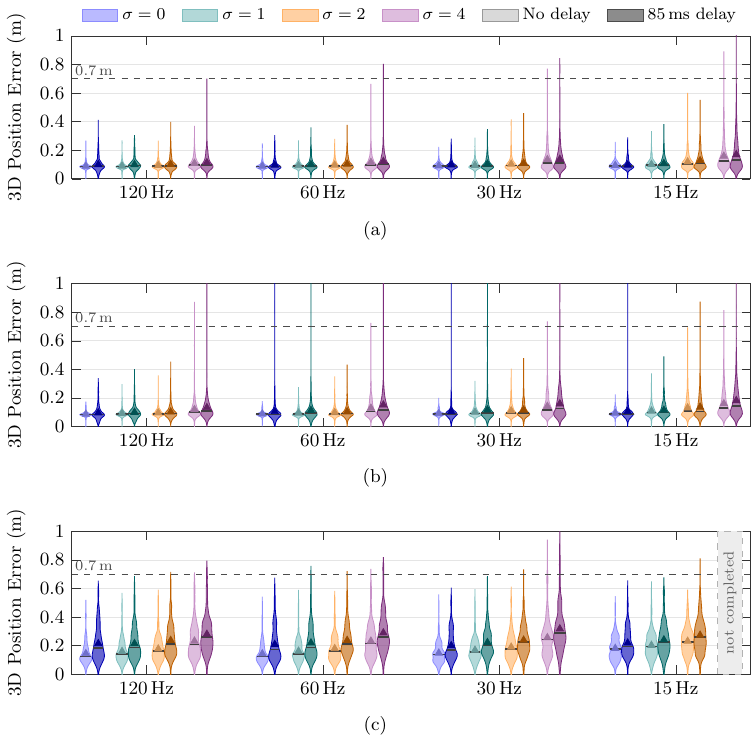}

  \caption{Distribution of the per-sample 3D position error across all 32 detection-rate / noise / delay configurations, for each circuit: (a) flight-01p-ellipse, (b) flight-07p-lemniscate, (c) flight-14p-trackRATM. Within each (rate, $\sigma$) group, the lighter violin shows the minimum-delay condition and the darker violin the 85\,ms-delay condition; the triangle marks the mean and the horizontal bar the median. The dashed line marks a 0.7\,m error threshold. The grey band in (c) at 15\,Hz, $\sigma$=4 marks the configurations that did not yield a complete trajectory.}
  \label{fig:degrad}
\end{figure*}

For this offline evaluation the gate-assignment threshold was widened from its 1\,m operational value to 2\,m: under the most degraded detections the estimate can drift beyond the operational 1\,m gate, at which point every detection would be rejected and the run would return no trajectory at all, so the wider gate lets these configurations still complete and yield a position-error metric rather than a single ``not completed'' outcome. Fig.~\ref{fig:degrad} shows, for each circuit (a--c), the distribution of the per-sample 3D position error over the flight for every configuration, grouped by detection rate and noise level, with the minimum-delay and 85\,ms-delay results shown side by side. A dashed line in each panel marks a 0.7\,m error threshold, roughly half the inner opening of a gate, beyond which the estimate would risk clipping a gate.

For flight-01p-ellipse (Fig.~\ref{fig:degrad}a), the mean error stays close to 0.09\,m for $\sigma \le 2$ at every rate and delay, and rises only at $\sigma$=4, and there mainly at the lower rates, to about 0.13--0.17\,m. The upper tails approach or exceed the 0.7\,m threshold only at $\sigma$=4, an effect the 85\,ms delay amplifies; every configuration completes the trajectory.

For flight-07p-lemniscate (Fig.~\ref{fig:degrad}b), the mean error stays low throughout (about 0.08--0.18\,m, rising with $\sigma$), but the 85\,ms delay excites a distinct outlier mode: rare excursions reaching roughly 1\,m appear in the delayed condition even at $\sigma$=0, whereas at that noise level the minimum-delay run stays bounded below 0.2\,m. These extremes are tied to the track geometry and aggravated by the delay rather than caused by detection noise, and they grow more frequent as $\sigma$ increases; every configuration completes.

For flight-14p-trackRATM (Fig.~\ref{fig:degrad}c), degradation effects are strongest and most systematic: the mean error increases monotonically with $\sigma$, from about 0.14--0.18\,m at $\sigma$=0 (minimum delay) to 0.23--0.31\,m at $\sigma$=4. The 85\,ms delay adds a further offset of roughly 0.05--0.08\,m at the higher rates, lifting the $\sigma$=0 mean to about 0.20\,m. Lower detection rates compound the effect, and the most demanding configuration, 15\,Hz with $\sigma$=4, fails to produce a complete trajectory under both delay conditions, the only failure observed across all 96 configurations.

Across the three circuits, detection noise $\sigma$ is the dominant degradation factor: it drives both the mean error and the frequency of spurious large-error samples, a direct argument for the geometric keypoint precision targeted in Sec.~\ref{sec:exp_detector}. Detection rate is secondary: between 120 and 60\,Hz there is no appreciable difference, and 30\,Hz stays accurate although its upper tails begin to approach the threshold, so a rate near 60\,Hz is the practical operating point; only at 15\,Hz does the rate compound noticeably with $\sigma$. The 85\,ms delay may seem the least impactful of the three on the easier tracks, where even with the delay compensation active it leaves only a minor residual, shifting the violins slightly upward and stretching their tails. On the harder and more aggressive trackRATM, however, it has to be taken closely into account: the faster motion makes the uncompensated part of the delay error grow, raising the mean error and increasing the incidence of spurious values that, left untreated, can drive the estimate off the track and cause crashes.

Overall, the mean 3D position error remains well below the 0.7\,m threshold, which corresponds to roughly half the inner opening of a gate, for the large majority of configurations, with the single failure case corresponding to an extreme combination of degradation factors well beyond what was observed during the live competition.

\subsection{Dual-State EKF and A2RL System Integration}
\label{sec:exp_system}

The final evaluation runs the complete system onboard the racing drone during the A2RL competition, where the estimator closes the loop with the controller in real time and no external ground truth is available (Sec.~\ref{sec:exp_setup}). We examine two aspects: the behaviour of the dual-state estimator on the recorded flights, and the outcome of the full runs.

\textbf{Dual-state estimation.} During a race the drone does not always have gates in view, so global PnP updates arrive in bursts separated by prediction-only gaps. Each update corrects the inertial drift accumulated since the previous one as a discrete step, and after a long gap this correction can be large; fed directly to the controller it would appear as an abrupt setpoint discontinuity. The internal EKF state absorbs these corrections at full magnitude, whereas the external, controller-facing pose applies the first-order exponential moving average of Eq.~\ref{eq:ext_smoothing} ($\alpha = 0.1$) at 200\,Hz to the map-to-odom correction, which spreads each correction over several samples; the factor $\alpha = 0.1$ was selected as a balance between smoothing and tracking lag. Table~\ref{tab:dual_state} quantifies this on two competition flights via the per-sample step magnitude, the norm of the change between consecutive 200\,Hz poses. The nominal statistics are essentially identical, with mean and median steps of about 0.02 and 0.01\,m for both states on both flights, so the smoothing neither lags nor distorts ordinary tracking.

The difference is confined to the tail. The largest raw EKF steps, 0.85 and 0.90\,m on the two flights, are the discrete corrections applied after long visibility gaps; the smoothing absorbs them and they never reach the controller. The largest steps the external state itself takes, 0.18 and 0.13\,m, occur at different times and locations on the circuit and are not those suppressed jumps passed through: they are the ordinary behaviour of a trailing state steadily catching up to the internal one, spread across many samples rather than applied at once. The 99th-percentile step falls correspondingly, from about 0.085 to 0.065\,m. The controller therefore never sees the large discrete jumps of the raw estimate, while the estimate it does receive is otherwise unchanged.

\begin{table}[t]
  \centering
  \caption{Per-sample step magnitude (norm of the change between consecutive 200\,Hz poses, metres) of the internal (raw EKF) and external (controller-facing) states on two A2RL competition flights. Lower is better; best per flight in bold.}
  \label{tab:dual_state}
  \setlength{\tabcolsep}{4pt}
  \small
  \begin{tabular*}{\textwidth}{@{\extracolsep{\fill}}lcccc}
    \toprule
    & \multicolumn{2}{c}{Flight A (fastest)} & \multicolumn{2}{c}{Flight B} \\
    \cmidrule(lr){2-3}\cmidrule(lr){4-5}
    Step magnitude (m) & Internal & External & Internal & External \\
    \midrule
    Mean            & 0.020 & 0.020 & 0.018 & 0.017 \\
    Median          & 0.010 & 0.008 & 0.010 & 0.010 \\
    99th percentile & 0.085 & \textbf{0.067} & 0.086 & \textbf{0.062} \\
    Maximum         & 0.853 & \textbf{0.177} & 0.895 & \textbf{0.132} \\
    \bottomrule
  \end{tabular*}
\end{table}

\begin{figure*}[t]
  \centering
  \includegraphics{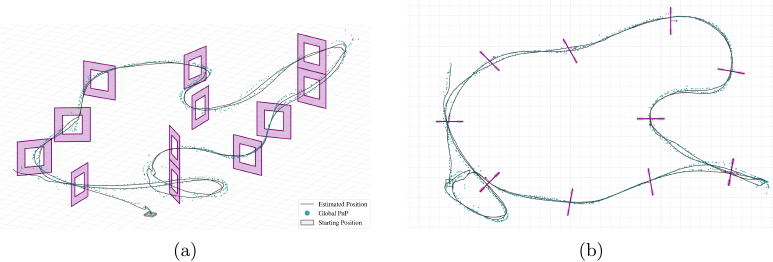}
  \caption{Estimated trajectory (black) and global PnP updates (teal) over the A2RL circuit map for a completed two-lap run, shown in 3D (a) and top-down (b) views.}
  \label{fig:full_circuit}
\end{figure*}

\textbf{Full-system integration.} Running entirely onboard the Jetson Orin NX, the complete detection, global-PnP, and dual-state EKF pipeline localized the drone in real time throughout the race (Fig.~\ref{fig:full_circuit}). Across the event the system completed 21 full two-lap runs of the A2RL circuit, spanning qualifying, pre-final testing, multi-drone testing, and the finals themselves (both multi-drone and time-trial), with a best time of 47.36\,s over the two laps, placing 6th in the competition. The robustness of the localization also paid off in the head-to-head multi-drone races: by completing runs while other competitors crashed out, the system finished first in some of those races, and the points earned secured 2nd place in the silver group of the multi-drone event. A video summary of the team's participation in the finals is available at \url{https://vimeo.com/1162806489}.

\textbf{Onboard runtime.} Table~\ref{tab:runtime} breaks down the per-stage processing time of the pipeline on the Jetson Orin NX at the competition operating point. The CPU-side image preprocessing and the GPU detector inference dominate the perception budget at 23.3 and 15.3\,ms on average, the per-gate and global PnP solves add 2.3 and 7.3\,ms, and the EKF predict and update steps are negligible at 0.03 and 0.13\,ms. The 48.7\,ms perception subtotal is consistent with the 15--25\,Hz global-PnP update rate observed in flight, while the 200\,Hz IMU prediction runs uninterrupted between updates. The subtotal maximum is the sum of the per-stage maxima and therefore an upper bound on the worst-case perception latency. These are processing times; under the concurrent load of the full race stack the end-to-end measurement delay reaches 85\,ms, which the dual-state EKF's rollback compensation absorbs. Under the MAXN SUPER power mode (uncapped, $\sim$40\,W module ceiling), the localization stack draws 8.8\,W and uses 38\,\% total CPU, 24\,\% average GPU (peaking near 98\,\% during inference), and 3.7\,GB RAM, leaving substantial headroom for the controller and the rest of the autonomy stack. Because the pipeline performs no continuous feature tracking, its per-frame cost is a single GPU detector inference plus a bounded CPU PnP solve rather than growing with the number of tracked features; the heavy perception runs on the GPU and the CPU carries only lightweight geometry and filtering, whereas monocular VIO front-ends on comparable embedded hardware are CPU-bound and occupy one to several full cores \cite{VIO-Jetson-Benchmark-Jeon}.

\begin{table}[t]
  \centering
  \caption{Onboard per-stage processing time on the NVIDIA Jetson Orin NX, on a replayed race sequence with only the localization stack running.}
  \label{tab:runtime}
  \footnotesize
  \setlength{\tabcolsep}{5pt}
  \begin{tabular*}{\textwidth}{@{\extracolsep{\fill}}llc}
    \toprule
    Stage & Device & Time (ms), mean\,/\,max \\
    \midrule
    Image preprocess (letterbox)       & CPU & 23.32\,/\,31.18 \\
    Detector inference (TensorRT)      & GPU & 15.29\,/\,34.97 \\
    Detector postprocess               & CPU & 0.18\,/\,0.30 \\
    Per-gate PnP (IPPE) + Hungarian    & CPU & 2.28\,/\,4.75 \\
    Global PnP (RANSAC+AP3P, IRLS)     & CPU & 7.32\,/\,13.87 \\
    Geometric filter bank              & CPU & 0.32\,/\,0.70 \\
    \midrule
    Perception subtotal                &     & 48.71\,/\,85.77 \\
    \midrule
    EKF predict (per IMU sample)       & CPU & 0.03\,/\,0.04 \\
    EKF update (rollback + replay)     & CPU & 0.13\,/\,0.29 \\
    \bottomrule
  \end{tabular*}
\end{table}

 \section{Discussion}
\label{sec:discussion}

The experiments indicate that, in this setting, accuracy is governed by the measurement geometry more than by the filter: the joint non-planar solve is what keeps the estimate bounded, since with the same filter single-gate updates make it diverge on the non-planar tracks. Among the degradation factors, keypoint noise dominates while rate and delay play a secondary role on all but the most aggressive track, which supports placing the effort on geometric corner precision in the detector rather than on raw throughput. Onboard, the sparsity of the updates adds a practical issue: corrections after long visibility gaps are large, and the dual-state output keeps them away from the controller.

\subsection{Limitations}

The proposed approach has several limitations that define its current scope and suggest directions for further development:
\begin{itemize}
    \item \textbf{Dependence on a known landmark map and gate visibility.} The method assumes that the geometry and global pose of the racing gates are known beforehand. Moreover, at least one gate must be periodically visible to provide an absolute correction; during gate-sparse sections the estimator relies exclusively on inertial propagation and therefore temporarily accumulates drift.
    \item \textbf{Limited end-to-end quantitative validation.} Because of residual calibration inconsistencies in the public TII dataset, the quantitative localization experiments use ground-truth gate corners reprojected through a consistent camera model, with controlled pixel noise matching the detector accuracy measured on held-out real images. These experiments therefore characterize the assignment, PnP, and filtering stages, but are not a detector-in-the-loop evaluation on the public dataset. Conversely, the complete perception-to-control pipeline was validated at A2RL, where no external ground truth was available. Quantitative ground-truth evaluation and real-world end-to-end validation are thus demonstrated in complementary, rather than identical, experimental settings.
    \item \textbf{Sensitivity to camera calibration.} Residual intrinsic and extrinsic calibration errors directly affect the geometric accuracy of PnP and currently impose a lower bound on the achievable localization accuracy. This is particularly relevant in racing, where impacts and hardware replacements can modify the camera calibration.
    \item \textbf{Rolling-shutter approximation.} All detected gate corners are treated as if captured simultaneously. With a rolling-shutter camera, different image rows correspond to slightly different acquisition times, introducing a motion-dependent geometric error that grows with translational and angular velocity.
    \item \textbf{Attitude representation.} The EKF uses Euler angles, chosen for simplicity over a quaternion, whose unit-norm constraint complicates covariance consistency in a standard EKF, and therefore retains the pitch singularity at $\pm 90^\circ$. The A2RL trajectories remained well within this limit (pitch peaked at $+65^\circ$, where the conditioning factor $\sec\vartheta$ stays below $2.4$), but more aggressive manoeuvres could approach the poorly conditioned region.
\end{itemize}

 \section{Conclusions}

This paper presented a monocular-inertial localization system for high-speed autonomous drone racing that provides drift-free global state estimation against a known gate map, using only a monocular rolling-shutter camera and an IMU. Unlike approaches that use gate observations to correct a VIO front-end, the proposed method uses the gates as its only visual reference, eliminating continuous feature tracking while retaining real-time onboard operation. The main conclusions are:
\begin{itemize}
    \item Precise gate-corner localization is critical for geometry-based state estimation. Replacing the standard OKS keypoint objective with a Euclidean-distance loss reduced the mean corner error from 2.30 to 1.72\,px (25\%) and the median from 1.86 to 1.27\,px (32\%), without degrading detection performance. Training on synthetic and domain-adapted images together raised pose mAP50-95 on real images from 0.689 (synthetic only) to 0.836, with no labelled real image in the training set.
    \item Joint multi-gate geometry substantially improves pose estimation over individual gates. The global PnP reduced the mean per-measurement position error from 0.153--0.253\,m to 0.085--0.130\,m across the three circuits, and completed all three in closed loop, whereas the single-gate solve diverged on two of them.
    \item Absolute gate references prevent drift accumulation. On the public TII drone-racing dataset, driven by reprojected gate corners with 2\,px noise and 85\,ms delay, the complete estimator achieved an ATE RMSE of 0.113, 0.120, and 0.203\,m on the ellipse, lemniscate, and trackRATM circuits, with yaw RMSE between $0.80^\circ$ and $2.75^\circ$. This is comparable to the strongest prior gate-based monocular methods while avoiding a VIO front-end, whereas the learned-inertial and visual-inertial baselines, lacking a global reference, reached 1.4--22\,m.
    \item The estimator degrades gracefully as the visual measurements worsen. Across 96 combinations of keypoint noise, detection rate, and perception delay, keypoint noise was the dominant factor, while the update rate had a secondary effect that compounded noticeably with noise only at 15\,Hz. Only the most extreme combination, 15\,Hz updates with 4\,px noise (more than twice the detector's measured error), failed to complete a circuit.
    \item The dual-state EKF decouples localization corrections from control. Sparse global updates produced corrections of up to 0.90\,m in the internal EKF state, while the largest controller-facing step was 0.13--0.18\,m and nominal steps were essentially unchanged, so smoothing only the global map correction shields the controller without noticeably filtering the drone's fast dynamics.
    \item The complete system runs in real time onboard under competition conditions. On an NVIDIA Jetson Orin NX, it delivered global PnP updates at 15--25\,Hz and inertial prediction at 200\,Hz, with a mean perception processing time of 48.7\,ms. At A2RL it localized the drone through 21 complete two-lap runs, from qualifying through the finals, with a best time of 47.36\,s over two laps, placing 6th overall. In the multi-drone races, robustness rather than raw speed proved decisive: by completing runs in which other competitors crashed out, the system finished first in some of those races and secured 2nd place in the silver group.
\end{itemize}

\subsection{Future Work}

Future work will focus on three directions that directly extend the proposed architecture. First, we will exploit the map geometry directly in image space. Reprojecting the known gate corners through the current pose estimate predicts where each corner should appear, so detections can be assigned to map gates by matching predicted and detected corners in the image, removing the per-gate PnP solves that the current assignment relies on and the processing time they take. The same reprojection model also enables a direct, tightly coupled update in which corner residuals enter the filter without first being collapsed into a global PnP pose. Such an update could exploit partial gate observations, propagate individual keypoint uncertainty, and support online camera calibration with explicit rolling-shutter compensation, while preserving the multi-gate geometry that proved critical in our experiments. We will compare it against the present PnP-based update, to quantify whether these gains outweigh the loss of the explicit intermediate pose that makes the current pipeline easy to inspect and debug.

Second, the EKF will be reformulated as an error-state estimator with a non-singular orientation representation. Besides removing the limitations of Euler angles during highly aggressive manoeuvres, this formulation will facilitate incorporating information already available onboard, particularly the commanded thrust and body-rate inputs, to improve prediction during intervals in which no gate is visible.

Third, we will study higher-rate gate perception and more efficient scheduling of the detection and estimation pipeline. The degradation study indicates that localization remains accurate at update rates well below the camera frame rate, suggesting that computation can be allocated adaptively according to gate visibility, flight dynamics, and estimator uncertainty. Conversely, reducing perception latency and increasing the update rate when approaching gates or during aggressive manoeuvres could further improve robustness, without requiring continuous visual feature tracking.

Beyond the architecture, a detector-in-the-loop evaluation against motion-capture ground truth, on flights with a reliable camera calibration, would close the validation gap noted among the limitations.

\backmatter

\bmhead*{Acknowledgements.}

We thank the A2RL organization for running the competition and for its work in advancing research on autonomous drone racing. We are grateful to Krutharth Mohan for trusting us throughout the competition and supporting us through its most demanding moments. We also thank the participating teams, from whom we learned a great deal, for their help with technical issues and their encouragement. We especially thank Francisco José Anguita Chamorro, a member of the team in Abu Dhabi, for an outstanding contribution to the technical and research work and to the team's morale, which was decisive for our qualification. We also thank Alejandro Rodriguez Ramos for his substantial help in developing the detection pipeline and for sharing his broad expertise. Finally, we thank the members of the CVAR group, who supported and encouraged us remotely.

\section*{Statements and Declarations}

\begin{itemize}
\item \textbf{Funding.} This work has been partially supported within the project SHEREC ``Safe Healthy and Environmental Ship Recycling'', Reference: 101136056, funded by the European Union under the Horizon Europe Program HORIZON-CL4-2023-HUMAN-01-CNECT. It has also been partially supported through the prizes obtained in the A2RL competition, provided by ASPIRE. The work of J.~Melero-Deza and R.~Perez-Segui is supported by the Pre- and Post-Doctoral Program of the Science, University and Innovation Department of the Madrid Government (partially funded by FEDER/EU).
\item \textbf{Competing interests.} The authors declare no competing interests.
\item \textbf{Data availability.} The drone-racing dataset used for evaluation is publicly available~\cite{RATM-Dataset-Bosello}. The A2RL competition flight logs and the gate-detection training and validation images are not publicly available, as they were obtained within the A2RL competition; they are available from the corresponding author on reasonable request and with permission of the A2RL organisers.
\item \textbf{Code availability.} The gate-keypoint detector was trained with a modified Ultralytics YOLO that implements the Euclidean keypoint loss (\url{https://github.com/CVAR-A2RL/ultralytics}) and runs onboard through a ROS~2 inference node (\url{https://github.com/cvar-vision-dl/yolo-ros2-inference}). The synthetic training images were rendered in the open-source Gazebo simulator and domain-adapted with the public CUT implementation~\cite{CUT-Park} in its FastCUT mode (\url{https://github.com/taesungp/contrastive-unpaired-translation}). The dual-state EKF is available as the \texttt{simple\_ekf} state-estimator plugin of Aerostack2~\cite{Aerostack2-FernandezCortizas} (\url{https://github.com/aerostack2/aerostack2}; documentation at \url{https://aerostack2.github.io/}). The gate assignment and global PnP code is available from the corresponding author on reasonable request.
\item \textbf{Author contributions.} Roles according to the Contributor Roles Taxonomy (CRediT, \url{https://credit.niso.org/}):\par\smallskip
\begin{tabular}{@{}ll@{}}
  Conceptualization             & R.D.G., M.F.C., M.M., P.C. \\
  Data curation                 & R.D.G. \\
  Formal analysis               & R.D.G. \\
  Funding acquisition           & P.C. \\
  Investigation                 & R.D.G., J.M.D., R.P.S. \\
  Methodology                   & R.D.G., J.M.D., M.M., P.C. \\
  Project administration        & P.C. \\
  Resources                     & R.P.S., M.F.C., M.M., P.C. \\
  Software                      & R.D.G., J.M.D., M.F.C. \\
  Supervision                   & M.M., P.C. \\
  Validation                    & R.D.G., R.P.S. \\
  Visualization                 & R.D.G. \\
  Writing -- original draft     & R.D.G. \\
  Writing -- review and editing & R.D.G., J.M.D., R.P.S., M.F.C., M.M., P.C.
\end{tabular}\par\smallskip
All authors read and approved the final manuscript.
\end{itemize}

\end{document}